\pdfoutput=1

\documentclass[10pt,twocolumn,letterpaper]{article}

\usepackage[pagenumbers]{cvpr} %

\usepackage{bm}
\usepackage{multirow}
\usepackage{makecell}
\usepackage{colortbl}
\usepackage{adjustbox}  %

\usepackage{microtype}
\newcommand{\TIV}{\textsc{tiv}}
\newcommand{\TV}{\textsc{tv}}
\newcommand{\CA}{\operatorname{CA}}
\newcommand{\R}{\mathbb{R}}

\newcommand{\method}[3]{#1~\cite{#2}\textsubscript{#3}}
\newcommand{\learned}{$^{\star}$}
\newcommand{\gain}[1]{\,{\scriptsize\textcolor{green!50!black}{$\uparrow$#1}}}
\newcommand{\na}{--}

\AtBeginDocument{\crefname{subtable}{Tab.}{Tabs.}\Crefname{subtable}{Table}{Tables}}

\definecolor{cvprblue}{rgb}{0.21,0.49,0.74}
\usepackage[pagebackref,breaklinks,colorlinks,allcolors=cvprblue]{hyperref}

\def\confName{CVPR}
\def\confYear{2027}

\title{Time Flies: Preserving Temporal Information in Video LLMs\\at Ultra-Low Token Budgets}

\author{
Ahmed Nasri$^{1}$ \qquad Ahmed Farrag$^{1}$ \qquad M. Usman Rafique$^{2}$\\[4pt]
$^{1}$Ain Shams University \qquad $^{2}$Zoox\\
}

\begin{document}
\maketitle
\begin{abstract}
Video large language models (Video-LLMs) excel at video understanding, yet processing dense visual-token sequences remains a major computational bottleneck, motivating compression methods that balance efficiency and accuracy. Existing training-free and lightweight learned methods are nearly lossless at 10--30\% token retention. However, under extreme compression (1.5--5\% retention), fine-grained temporal understanding deteriorates disproportionately. We attribute this to their design, which prunes or merges away the per-frame deviations that we argue carry key temporal information. We instead reformulate video token compression as a self-supervised latent reconstruction problem, in which a lightweight 39M-parameter compressor, trained in only 6 single-GPU hours, learns a compact representation that reconstructs the full visual feature set. We further factorize this latent space into time-invariant (\TIV) tokens, capturing semantic content shared across the video, and per-frame time-variant (\TV) tokens, preserving frame-specific temporal residuals. On LLaVA-OneVision-7B and LLaVA-Video-7B at 1.5--5\% token retention, our reusable compressor achieves state-of-the-art results on temporal benchmarks, outperforming the second-best method by up to 9.2 points and retaining over 96\% of the full model's temporal accuracy, while remaining competitive on general benchmarks. It also speeds up time-to-first-token by up to $2.4\times$ on an A100 GPU and reduces prefill FLOPs to 2.5\%. This offers a new perspective on temporally aware token compression.
\end{abstract}

\section{Introduction}
\label{sec:intro}

\begin{figure}[t]
  \centering
  \includegraphics[width=\linewidth]{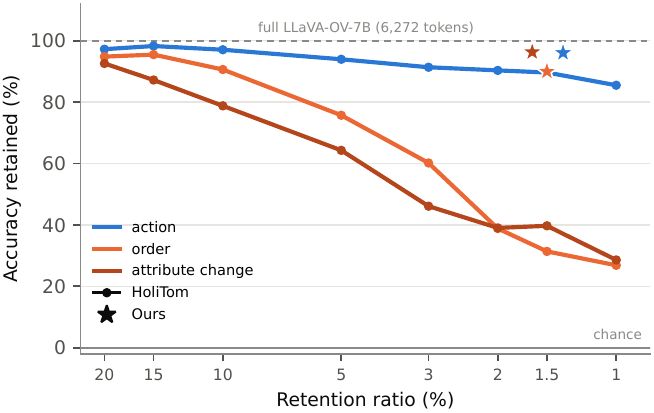}
  \caption{\textbf{Temporal understanding collapses under extreme compression.} TempCompass accuracy per dimension for HoliTom~\cite{holitom}, the strongest training-free method, as the retention ratio decreases: appearance-related dimensions degrade gracefully, while order and attribute change, which require relating frames, drop sharply. Other training-free and lightweight learned methods behave similarly (supplementary material). Stars ({\small$\bigstar$}) mark our method at 1.5\% retention, which preserves temporal accuracy.}
  \label{fig:teaser}
\end{figure}

Video large language models (Video-LLMs)~\cite{videochat,videollava,llavaov,llavavideo} have made remarkable progress in video understanding and are increasingly deployed in applications such as monitoring, sports analysis and step-by-step instruction following, which require reasoning about the order and progression of events, not only recognizing the scene or action. Their cost is driven by visual tokens: 32 frames already produce over 6,000 tokens in LLaVA-OneVision~\cite{llavaov}, and prefill cost grows quadratically with sequence length~\cite{transformer}. A growing body of work therefore reduces visual tokens by removing the redundancy in vision-encoder outputs, trading efficiency against accuracy.

Training-free methods prune or merge tokens with hand-designed rules: attention-based saliency~\cite{visionzip}, similarity-based merging across space and time~\cite{dycoke,prunevid,fastvid,holitom}, or question-guided selection~\cite{fastv,pdrop,sparsevlm}. They are plug-and-play and nearly lossless at 10--30\% retention. Learned compressors~\cite{llamavid,llavamini,pvc,longvu,vqtoken} reach higher compression but require large-scale training with the full LLM, producing a new model rather than a reusable component.

We observe that training-free compression fails in a specific way at extreme budgets (\cref{fig:teaser}): as the retention ratio drops, accuracy on appearance-oriented questions stays comparatively robust, while fine-grained temporal understanding, such as order and attribute change, collapses. We argue that the cause is structural. When tokens from different frames are merged into a shared representative, their individual deviations are no longer preserved, and as the budget tightens, increasingly dissimilar tokens must be merged or discarded, so subtle temporal changes are the first to be lost.

Video tokenizers for generation~\cite{magvit2,titok,larp,elastictok,tivtok} learn compact codes of pixels, often borrowing from video codecs that store reference frames and only the residual change between them (I/P frames in H.264/HEVC~\cite{h264,hevc}). We argue that this principle carries over to video understanding when reconstruction is performed in the visual feature space rather than in pixels. We therefore formulate video token compression as budget-constrained latent reconstruction: instead of selecting original tokens, a lightweight encoder maps the visual features to a compact set of latent tokens from which a decoder reconstructs the full feature set, so that information is aggregated across the input and predictable redundancy is represented compactly. Following predictive coding, we factorize the latents into Time-Invariant (\TIV) tokens, which attend across the clip to represent shared content, and per-frame Time-Variant (\TV) tokens, which encode frame-specific semantic residuals. Nested \TV{} queries let a single compressor support multiple budgets. After reconstruction training, we discard the decoder and align the compressed tokens with a frozen Video-LLM through a lightweight projector trained on about 74k videos.

On LLaVA-OneVision-7B, our compressor is competitive with training-free methods on the general benchmarks MVBench~\cite{mvbench} and Video-MME~\cite{videomme} and, on the temporal benchmarks TempCompass~\cite{tempcompass} and TVBench~\cite{tvbench}, retains about 98\% of the full model's accuracy with 1.5--5\% of the visual tokens, outperforming second-best methods by up to 9.2 points.

In summary, our contributions are:
\begin{itemize}[leftmargin=*,itemsep=2pt,topsep=2pt]
  \item \textbf{Reconstruction-based formulation.} We formulate the compression of pretrained visual tokens for video understanding as budget-constrained latent reconstruction, moving beyond the selection and merging of original tokens.
  \item \textbf{Temporally factorized, multi-budget compression.} We combine clip-level \TIV{} tokens with per-frame \TV{} tokens and nested \TV{} budgets in a lightweight compressor that supports multiple compression rates.
  \item \textbf{Temporal preservation under extreme compression.} Benchmark evaluations and latent-space analyses show consistent gains over training-free baselines and about 98\% retention of full-token temporal performance at 1.5--5\% token retention.
\end{itemize}

\section{Related Work}
\label{sec:related}

\noindent\textbf{Video-LLMs.}
Video-LLMs connect a pretrained vision encoder to an LLM through a projector or resampler~\cite{videochat,videollama,videochatgpt,videollava}; recent models such as LLaVA-OneVision~\cite{llavaov}, LLaVA-Video~\cite{llavavideo}, InternVL~\cite{internvl}, Qwen2.5-VL~\cite{qwen25vl}, VILA~\cite{vila} and NVILA~\cite{nvila} achieve strong results across benchmarks~\cite{videollmsurvey}. Each frame yields hundreds of visual tokens, so prefilling dominates inference cost, motivating token reduction.

\noindent\textbf{Training-free token compression.}
Training-free methods reduce tokens with hand-designed criteria, without modifying the model. Image-level methods target spatial redundancy: ToMe~\cite{tome} and LLaVA-PruMerge~\cite{prumerge} merge similar tokens, VisionZip~\cite{visionzip} keeps the tokens most attended within the vision encoder and merges the rest into a few contextual tokens, and FastV~\cite{fastv}, PyramidDrop~\cite{pdrop} and SparseVLM~\cite{sparsevlm} prune visual tokens inside the LLM according to the attention they receive from text tokens. Video methods additionally exploit redundancy across frames. DyCoke~\cite{dycoke} and PruneVid~\cite{prunevid} merge tokens that stay similar over consecutive frames, FastVID~\cite{fastvid} partitions the video into temporally ordered segments and prunes tokens by density within each, and HoliTom~\cite{holitom} merges temporally redundant tokens into their first occurrence within globally segmented clips before merging further inside the LLM. EarlyTom~\cite{earlytom} moves temporal merging into the vision encoder, and Du~\etal~\cite{du2026unified} cast reduction as a global allocation that keeps informative, non-redundant tokens and merges the rest by clustering. These methods are plug-and-play and nearly lossless at 10--30\% retention, but all keep or merge original tokens selected by importance or similarity, so at extreme budgets they discard the per-frame deviations that temporal questions depend on (\cref{sec:setup}).

\noindent\textbf{Learned token compression.}
Learned compressors build compact representations with trainable modules. Query-based resamplers such as the Q-Former of BLIP-2~\cite{blip2} and its video variants~\cite{videollama,timechat} aggregate visual features into a fixed number of learnable queries through cross-attention. Video-specific designs compress each frame into a few tokens~\cite{llamavid,llavamini}, compress progressively across frames~\cite{pvc}, aggregate tokens with learned temporal models~\cite{bimba,blip3video}, adapt reduction in space and time~\cite{longvu}, or quantize tokens into a small codebook~\cite{vqtoken}. These compressors are typically trained with the LLM through large-scale instruction tuning, yielding a new Video-LLM rather than a reusable component. The closest exception, FlexSelect~\cite{flexselect}, trains a selector for a frozen Video-LLM, but it keeps original tokens, conditions on the question and is trained for each target model. Lightweight compressors that can be reused across frozen Video-LLMs remain largely unexplored.

\noindent\textbf{Compact video tokenization.}
Tokenizers for generation learn compact latents by reconstructing pixels: VQ-VAE~\cite{vqvae} and MAGVIT~\cite{magvit,magvit2} quantize spatiotemporal patches, TiTok~\cite{titok} represents an image with 32 one-dimensional tokens, and LARP~\cite{larp}, ElasticTok~\cite{elastictok} and AdapTok~\cite{adaptok} learn holistic or adaptive token sets for video. Some borrow from video codecs, which store reference frames and only the residual change~\cite{h264}; TivTok~\cite{tivtok}, for instance, broadcasts time-invariant tokens across all frames and encodes only frame-specific changes in time-variant tokens. These works show that factorized, reconstruction-trained latents represent video compactly. We transfer this principle to semantic compression for frozen Video-LLMs: our compressor reconstructs vision-encoder features rather than pixels, and factorizes its latents into tokens shared across the clip and tokens specific to each frame.

\section{Method}
\label{sec:method}

\subsection{Problem Setup and Motivation}
\label{sec:setup}

Given a video of $T$ sampled frames, a frozen vision encoder produces $P$ visual tokens per frame, after the Video-LLM's standard $2\times$ spatial pooling ($P=196$ for LLaVA-OneVision). We denote the resulting features by $X=\{X_t\}_{t=1}^{T}$, where $X_t=\{x_{t,p}\}_{p=1}^{P}\in\R^{P\times d_v}$ contains the features of frame $t$. Our goal is to map the $TP$ features to a compact set of latent tokens for a frozen Video-LLM, without conditioning the compression on a text question.

For a fixed spatial position $p$, we decompose the feature across time as
\begin{equation}
  x_{t,p}=\bar{x}_p+e_{t,p},\qquad
  \bar{x}_p=\frac{1}{T}\sum_{t=1}^{T}x_{t,p}.
  \label{eq:decomp}
\end{equation}
Here, $\bar{x}_p$ is the clip-level mean, which captures content shared across frames, and $e_{t,p}$ is the deviation of frame $t$ from it, which captures frame-specific variation such as object motion, state changes or camera changes; it is a feature-space notion of temporal innovation rather than an explicit motion estimate. The mean is invariant to frame order and cannot, on its own, distinguish temporal order; the residuals, together with their temporal positions, carry what must be related to reason about change over time.

\noindent\textbf{Why merging can lose temporal variation.}
Suppose a group of tokens $G$ is represented by a single vector $r$, and let $m_G=\frac{1}{|G|}\sum_{i\in G}x_i$ be the group mean. The total squared reconstruction error can be written as
\begin{equation}
  \sum_{i\in G}\|x_i-r\|_2^2=\sum_{i\in G}\|x_i-m_G\|_2^2+|G|\,\|m_G-r\|_2^2.
  \label{eq:merge}
\end{equation}
This follows from writing $x_i-r=(x_i-m_G)+(m_G-r)$, whose cross-term vanishes because deviations from the mean sum to zero. The group mean is thus the best single representative under squared error, yet the variation around it is lost; for corresponding patches from different frames, this variation consists of their frame-specific deviations in \cref{eq:decomp}. Pruning discards the same information by removing the tokens that carry it.

For similarity-based merging of unit-normalized tokens, the within-group variation is also tied to the similarity threshold. Since $\sum_{i\in G}\|x_i-m_G\|_2^2=\tfrac{1}{2|G|}\sum_{i,j\in G}\|x_i-x_j\|_2^2$ and $\|x_i-x_j\|_2^2=2(1-\cos(x_i,x_j))$, if every pair in $G$ has cosine similarity at least $\tau$, then
\begin{equation}
  \sum_{i\in G}\|x_i-m_G\|_2^2\leq(|G|-1)(1-\tau).
  \label{eq:similarity-bound}
\end{equation}
At moderate compression, merging can use small groups of highly similar tokens. Tighter budgets require larger groups or lower thresholds, so a single representative absorbs more variation: shared content remains while frame-specific differences are averaged away, consistent with the temporal decline in \cref{fig:teaser}. Merging is not the only factor: \cref{sec:ablations} shows that aligning the compact tokens with the LLM also matters, which motivates our second training stage.

\begin{figure*}[t]
  \centering
  \includegraphics[width=\textwidth]{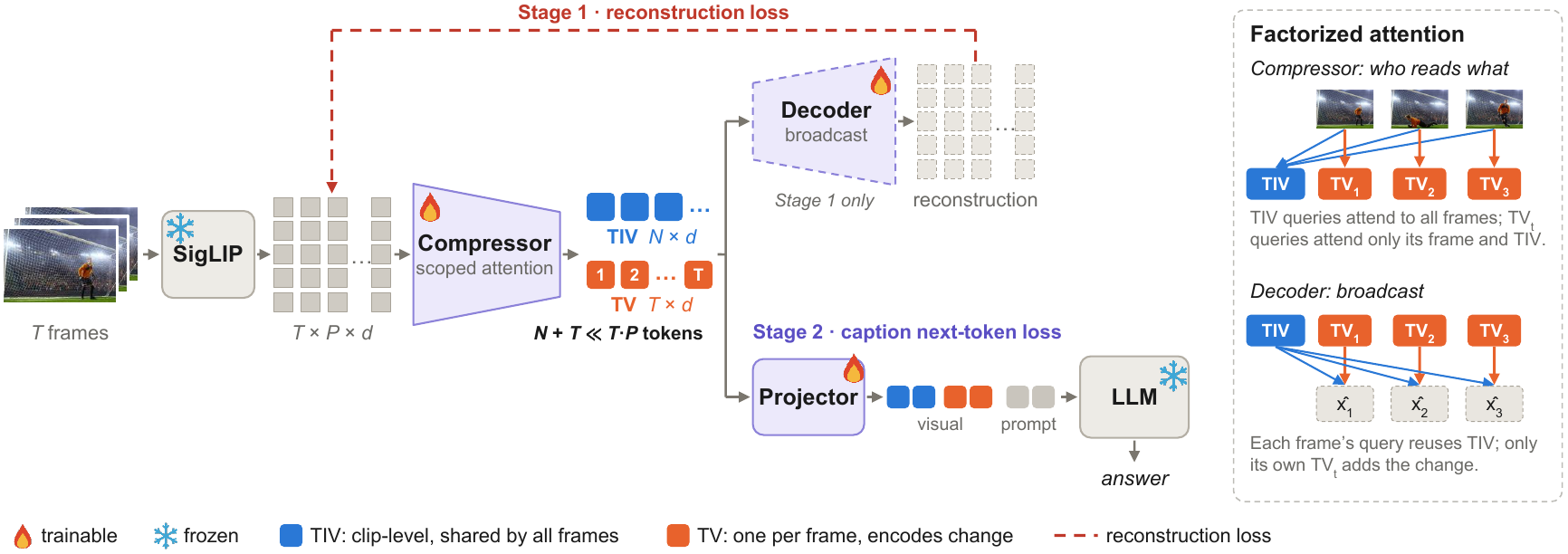}
  \caption{Overview of the proposed two-stage framework. In Stage~1, the compressor maps SigLIP features to clip-level \TIV{} tokens and frame-specific \TV{} tokens computed from mean-subtracted features. A reconstruction decoder broadcasts the shared \TIV{} tokens to every frame and combines them with the corresponding frame's \TV{} tokens to reconstruct the original visual features. In Stage~2, the decoder is removed and a lightweight projector aligns the compressed tokens with the input embedding space of a frozen Video-LLM.}
  \label{fig:method}
\end{figure*}

These observations motivate two design choices: learn a compact code by reconstructing the full visual feature set, and provide dedicated latent capacity for frame-specific information. Inspired by predictive video coding, which reuses reference content while representing changes separately~\cite{h264}, and by the time-invariant/time-variant factorization explored in video tokenization~\cite{tivtok}, we implement these choices with a factorized latent compressor (\cref{fig:method}).

\subsection{Temporally Factorized Latent Compressor}
\label{sec:compressor}

The compressor $E_\phi$ represents a video using two complementary groups of latent tokens with latent dimension $D$: $N$ time-invariant (\TIV) tokens $Z_{\mathrm{TIV}}\in\R^{N\times D}$ shared across the clip, and $S$ time-variant (\TV) slots $Z_{\mathrm{TV}}^{(t)}\in\R^{S\times D}$ for each frame $t=1,\ldots,T$. The \TIV{} tokens aggregate shared clip-level information, while the \TV{} tokens represent frame-specific information complementary to it. The complete latent representation is $Z=[Z_{\mathrm{TIV}};Z_{\mathrm{TV}}^{(1)};\ldots;Z_{\mathrm{TV}}^{(T)}]$, with $|Z|=N+ST$.

\noindent\textbf{Scoped attention.}
The compressor first projects each input feature to the latent dimension, $h_{t,p}=W_{\mathrm{in}}x_{t,p}$, and computes its temporal mean at each spatial position, $\bar h_p=\frac{1}{T}\sum_{t=1}^{T}h_{t,p}$. Let $Q_{\mathrm{TIV}}\in\R^{N\times D}$ denote the learned \TIV{} queries and $Q_{\mathrm{TV}}\in\R^{S\times D}$ the learned \TV{} slot queries shared across frames. We use $\CA(Q;Y)$ to denote cross-attention with queries $Q$ and keys and values from $Y$. The two groups use different attention scopes:
\begin{align}
  Z_{\mathrm{TIV}}
  &=\CA\!\left(Q_{\mathrm{TIV}};\{h_{t,p}+\tau_t\}_{t,p}\right),
  \label{eq:tiv}\\
  Z_{\mathrm{TV}}^{(t)}
  &=\CA\!\left(Q_{\mathrm{TV}}+\tau_t;
  \{h_{t,p}-\bar h_p+\tau_t\}_{p=1}^{P}\right),
  \label{eq:tv}
\end{align}
where $\tau_t$ is a learned temporal embedding for frame $t$, added to the corresponding features and queries. Thus, \TIV{} queries attend to the projected features of all frames, whereas the \TV{} queries for frame $t$ attend only to that frame's mean-subtracted features. Since the input projection is linear, $h_{t,p}-\bar h_p=W_{\mathrm{in}}e_{t,p}$; the \TV{} pathway therefore receives the projected residual defined in \cref{eq:decomp}.

\begin{figure}[t]
  \centering
  \includegraphics[width=\linewidth]{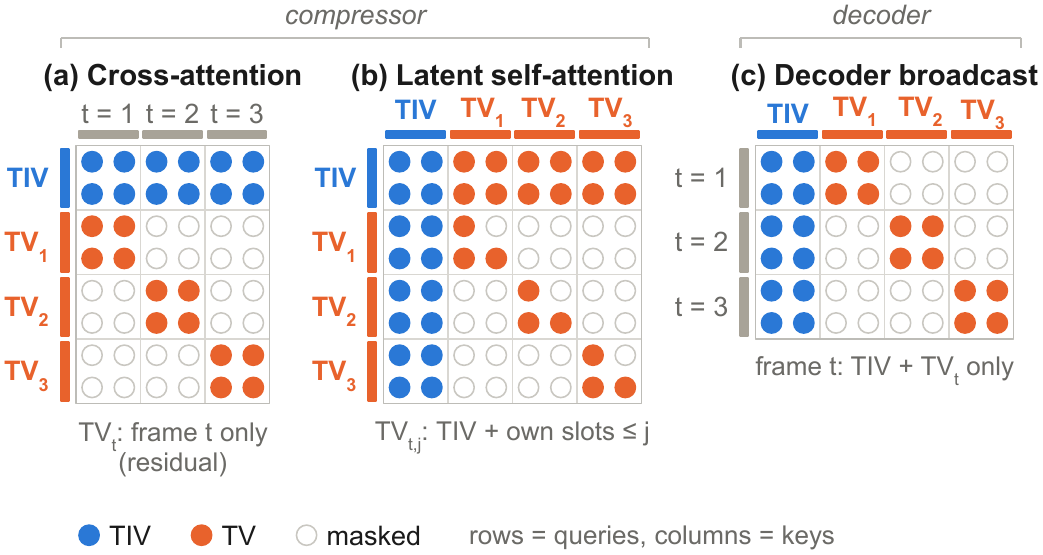}
  \caption{Attention scopes. (a)~In compressor cross-attention, \TIV{} queries attend to all frame features, while the \TV{} queries of frame $t$ attend only to its mean-subtracted features. (b)~In latent self-attention, \TIV{} tokens access the full latent set and each \TV{} slot accesses \TIV{} together with preceding slots of its own frame, which supports nested \TV{} prefixes. (c)~The Stage~1 decoder broadcasts \TIV{} to every frame, while frame $t$ is reconstructed from \TIV{} and its own \TV{} tokens only.}
  \label{fig:scopes}
\end{figure}

Latent self-attention follows complementary scopes (\cref{fig:scopes}): \TIV{} tokens attend to all latent tokens, while each \TV{} slot attends only to the \TIV{} tokens and to preceding \TV{} slots in its own frame, including itself. These scopes encourage \TIV{} to aggregate shared content and clip-level temporal structure, and \TV{} to represent frame-specific residuals conditioned on the shared representation. The compressor stacks Perceiver-style blocks~\cite{perceiver}, each containing scoped cross-attention to the projected patch features, scoped self-attention among latents, and a SwiGLU MLP, with pre-normalization using RMSNorm and QK-normalization. Further implementation details are provided in the supplementary material.

\noindent\textbf{Nested \TV{} budgets.}
Following the nested-prefix principle of Matryoshka representation learning~\cite{mrl}, we train an ordered bank of $S$ \TV{} slots per frame. Causal self-attention among a frame's slots ensures that slot $j$ depends only on slots $1,\ldots,j$. We also add a learned slot embedding to each slot output to distinguish its position in the ordered bank. Consequently, retaining the first $k$ slots of every frame yields a valid prefix representation. For a supported budget $k\in\mathcal{K}=\{1,2,4,8\}$, the compressed representation is
\begin{equation}
  Z_k=[Z_{\mathrm{TIV}};
  Z_{\mathrm{TV},1:k}^{(1)};\ldots;
  Z_{\mathrm{TV},1:k}^{(T)}],
  \label{eq:budget}
\end{equation}
where $Z_{\mathrm{TV},1:k}^{(t)}$ denotes the first $k$ slots of frame $t$, so that $|Z_k|=N+kT$. A single compressor thus supports multiple budgets, selected at inference time.

\subsection{Stage 1: Latent Learning by Reconstruction}
\label{sec:stage1}

A lightweight decoder $D_\psi$, used only during Stage~1, reconstructs each original patch feature from the shared and frame-specific latents. For output patch $(t,p)$, the decoder query $q^{\mathrm{dec}}_{t,p}=m+s_p+\tau'_t$ combines a shared mask token $m$, a learned spatial embedding $s_p$, and a temporal embedding $\tau'_t$, and the reconstruction at budget $k$ is
\begin{equation}
  \hat{x}^{(k)}_{t,p}=D_\psi(q^{\mathrm{dec}}_{t,p};
  Z_{\mathrm{TIV}},Z_{\mathrm{TV},1:k}^{(t)}).
  \label{eq:decoder}
\end{equation}
Each decoder query attends to all \TIV{} tokens and only the first $k$ \TV{} slots of its own frame, but not to other queries, so the shared representation is broadcast to every frame while frame-specific information is supplied locally. Setting $k=0$ gives a \TIV-only reconstruction (\cref{fig:scopes}c).

We train the compressor and decoder to reconstruct the original SigLIP features at every supported budget. On normalized encoder features, the reconstruction loss for a reconstructed feature $\hat{x}$ and target feature $x$ combines cosine distance and Smooth L1:
\begin{equation}
  \ell_{\mathrm{rec}}(\hat{x},x)
  =1-\cos(\hat{x},x)+\operatorname{SmoothL1}(\hat{x},x).
  \label{eq:recloss}
\end{equation}
The loss at budget $k$ is averaged over all frames and spatial tokens:
\begin{equation}
  \mathcal{L}_k=\frac{1}{TP}\sum_{t=1}^{T}\sum_{p=1}^{P}
  \ell_{\mathrm{rec}}\!\left(\hat{x}^{(k)}_{t,p},x_{t,p}\right).
  \label{eq:budget-loss}
\end{equation}
The Stage~1 objective averages the reconstruction losses for the \TIV-only setting and all nested \TV{} budgets, and includes a VICReg regularizer~\cite{vicreg}:
\begin{equation}
  \mathcal{L}_{\mathrm{Stage1}}
  =\frac{\sum_{k\in\{0\}\cup\mathcal{K}}w_k\mathcal{L}_k}
  {\sum_{k\in\{0\}\cup\mathcal{K}}w_k}
  +\lambda\mathcal{L}_{\mathrm{VICReg}}.
  \label{eq:stage1}
\end{equation}
We use $w_0=0.7$, $w_k=1$ for $k\in\mathcal{K}$, and $\lambda=0.1$. The $k=0$ term requires \TIV{} to reconstruct the clip without \TV{} support, encouraging shared content to be represented in the global stream and acting as \TV{} dropout. VICReg is applied within the \TIV{} tokens of each clip and within the \TV{} slots of each frame to prevent collapse within each group. All budget-specific reconstructions are computed from a single compressor encoding.

\begin{figure}[t]
  \centering
  \includegraphics[width=0.93\linewidth]{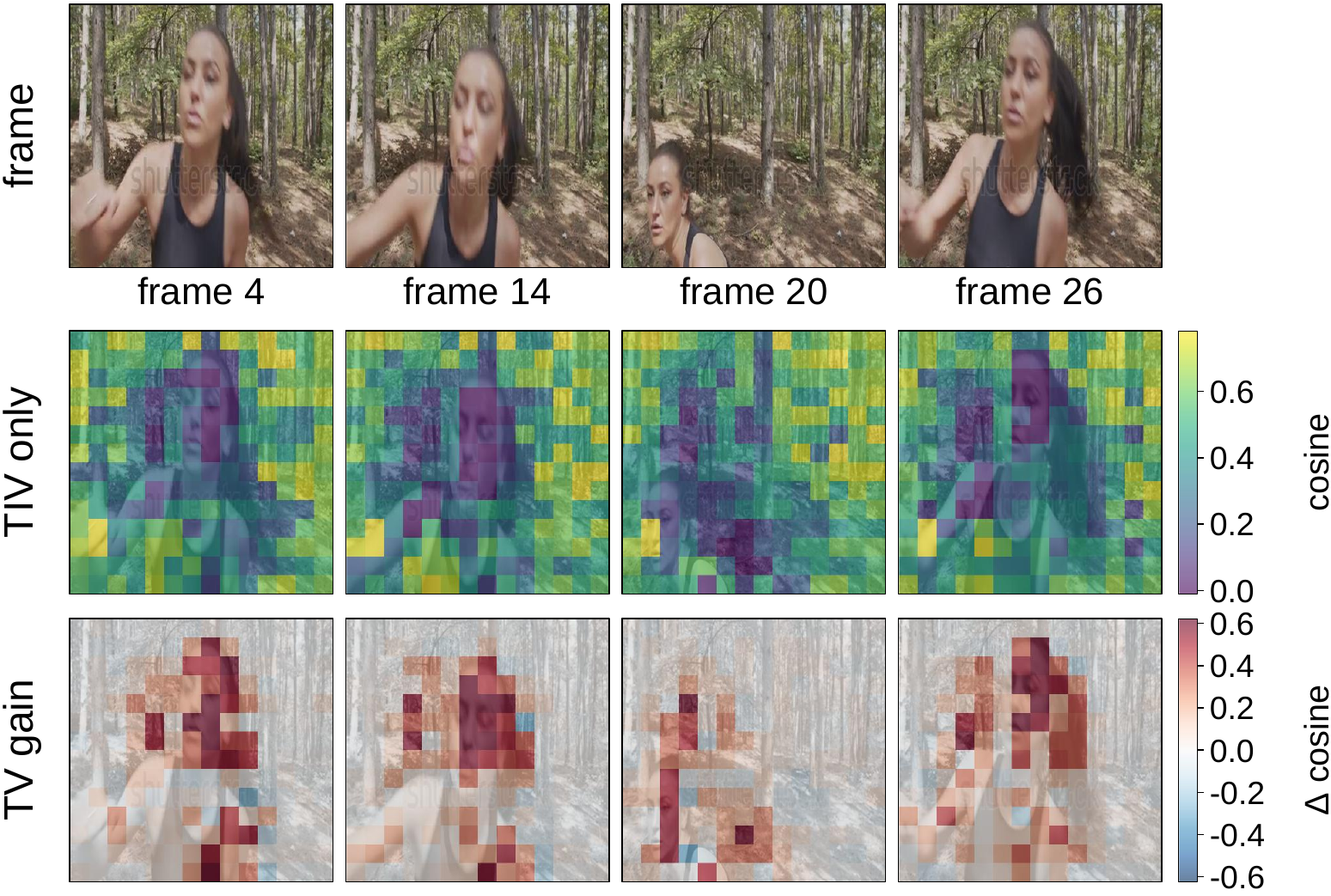}
  \caption{Qualitative analysis of the learned \TIV/\TV{} factorization on four frames of one clip. Middle: per-patch cosine similarity between the \TIV-only reconstruction and the original features. Bottom: gain from adding the frame's \TV{} tokens ($\Delta$ cosine). \TIV{} captures the static background, while \TV{} mainly improves the moving subject.}
  \label{fig:recon}
\end{figure}

\noindent\textbf{Qualitative reconstruction analysis.}
\Cref{fig:recon} visualizes the learned factorization: \TIV-only reconstruction captures the shared scene content, particularly the static background, and adding each frame's \TV{} tokens mainly improves regions associated with the moving subject, illustrating the complementary roles of the two streams.

\subsection{Stage 2: Alignment with a Frozen Video-LLM}
\label{sec:stage2}

After Stage~1, we discard the reconstruction decoder and map the latent tokens into the LLM embedding space using a lightweight two-layer MLP projector $g_\theta$, following the LLaVA-OneVision projector design~\cite{llavaov}. We add token-type embeddings to distinguish the two latent groups and frame embeddings to identify each \TV{} group, broadcast across the tokens of each group:
\begin{equation}
\begin{split}
  \widetilde Z_{\mathrm{TIV}}
  &=g_\theta(Z_{\mathrm{TIV}}+e_{\mathrm{TIV}}),\\
  \widetilde Z_{\mathrm{TV}}^{(t)}
  &=g_\theta(Z_{\mathrm{TV}}^{(t)}+e_{\mathrm{TV}}+f_t).
\end{split}
\label{eq:projector}
\end{equation}
For budget $k$, the projected tokens, ordered as in \cref{eq:budget}, replace the original visual tokens at the LLM input, followed by the text prompt.

We train with the vision encoder and LLM frozen in two phases. First, we align the projector alone on video captions, mixing in open-ended and multiple-choice QA during the final quarter of training. Second, we jointly adapt the compressor and projector using caption supervision only, with a lower learning rate for the compressor. Both phases use the standard next-token prediction loss on target response tokens. During training, each sample is presented at all supported \TV{} budgets and the language-model losses are averaged, aligning one shared model across compression levels.

At inference, we select a budget $k\in\mathcal{K}$ and use the corresponding \TV{} prefix. Because the compressed representation is independent of the text question, the video tokens can be computed once and cached for multiple questions about the same video.

\section{Experiments}
\label{sec:experiments}

\begin{table*}[t]
\centering
\caption{\textbf{Comparison with state-of-the-art methods on LLaVA-OV-7B} at $\leq$5\% retention. \learned: learned method; the others are training-free. Best in \textbf{bold}, second \underline{underlined}; \textcolor{green!50!black}{$\uparrow$}: margin over the second best. $^\dagger$Reported results; \na: not available.}
\label{tab:main}
\setlength{\tabcolsep}{5pt}
\resizebox{\textwidth}{!}{%
\begin{tabular}{lcccccccrr}
\toprule
\multirow{2}{*}{\textbf{Method}} & \textbf{FLOPs} & \textbf{FLOPs} & \textbf{Retention} &
\multirow{2}{*}{\textbf{MVBench}} & \multirow{2}{*}{\textbf{Video-MME}} & \multirow{2}{*}{\textbf{TempCompass}} & \multirow{2}{*}{\textbf{TVBench}} &
\multicolumn{2}{c}{\textbf{Avg.}} \\
\cmidrule(lr){9-10}
& \textbf{(T)}$\downarrow$ & \textbf{Ratio}$\downarrow$ & \textbf{Ratio} & & & & & \textbf{Score}$\uparrow$ & \textbf{\%}$\uparrow$ \\
\midrule
\rowcolor{gray!15} LLaVA-OV-7B & 41.6 & 100\% & 100\% & 58.3 & 58.3 & 69.5 & 47.2 & 58.3 & 100.0 \\
\midrule
\method{VisionZip}{visionzip}{CVPR'25}       & 2.3 & 5.4\% & 5\% & 45.2 & 48.2 & 60.0 & 36.0 & 47.4 & 81.3 \\
\method{FastVID}{fastvid}{NeurIPS'25}        & 2.3 & 5.4\% & 5\% & 53.0 & \underline{54.2} & 64.1 & \underline{43.1} & 53.6 & 91.9 \\
\method{HoliTom}{holitom}{NeurIPS'25}        & 2.0 & 4.8\% & 5\% & 55.6 & \underline{54.2} & \underline{65.2} & 42.1 & \underline{54.3} & \underline{93.1} \\
\method{Du~\emph{et al.}$^\dagger$}{du2026unified}{CVPR'26} & 2.0 & 4.8\% & 5\% & \textbf{56.4} & \textbf{55.0} & \na & \na & \na & \na \\
\rowcolor{blue!6} \textbf{Ours}\learned{} (320)         & 2.3 & 5.4\% & 5\% & \underline{55.7} & 53.8 & \textbf{68.9}\gain{3.7} & \textbf{46.6}\gain{3.5} & \textbf{56.3}\gain{2.0} & \textbf{96.6} \\
\midrule
\method{VisionZip}{visionzip}{CVPR'25}       & 1.6 & 3.8\% & 3\% & 42.2 & 46.3 & 55.7 & 35.4 & 44.9 & 77.0 \\
\method{HoliTom}{holitom}{NeurIPS'25}        & 1.4 & 3.4\% & 3\% & \underline{54.1} & \underline{52.3} & \underline{62.8} & \underline{39.2} & \underline{52.1} & \underline{89.4} \\
\rowcolor{blue!6} \textbf{Ours}\learned{} (192)         & 1.6 & 3.8\% & 3\% & \textbf{55.6}\gain{1.5} & \textbf{52.8}\gain{0.5} & \textbf{68.5}\gain{5.7} & \textbf{46.1}\gain{6.9} & \textbf{55.8}\gain{3.7} & \textbf{95.7} \\
\midrule
\method{VisionZip}{visionzip}{CVPR'25}       & 1.2 & 3.0\% & 2\% & 41.7 & 45.7 & 54.1 & 34.4 & 44.0 & 75.5 \\
\method{FastVID}{fastvid}{NeurIPS'25}        & 1.2 & 3.0\% & 2\% & 48.0 & 51.0 & \underline{61.0} & \underline{37.2} & 49.3 & 84.6 \\
\method{EarlyTom}{earlytom}{CVPR'26}         & 1.1 & 2.7\% & 2\% & 50.7 & 46.6 & 59.9 & 34.0 & 47.8 & 82.0 \\
\method{HoliTom}{holitom}{NeurIPS'25}        & 1.1 & 2.7\% & 2\% & 52.6 & 51.2 & 60.9 & 35.4 & \underline{50.0} & \underline{85.8} \\
\method{Du~\emph{et al.}$^\dagger$}{du2026unified}{CVPR'26} & 1.1 & 2.7\% & 2\% & \underline{52.9} & \underline{51.8} & \na & \na & \na & \na \\
\rowcolor{blue!6} \textbf{Ours}\learned{} (128)         & 1.2 & 3.0\% & 2\% & \textbf{54.2}\gain{1.3} & \textbf{52.5}\gain{0.7} & \textbf{68.3}\gain{7.3} & \textbf{46.4}\gain{9.2} & \textbf{55.4}\gain{5.4} & \textbf{95.0} \\
\midrule
\method{VisionZip}{visionzip}{CVPR'25}       & 1.1 & 2.5\% & 1.5\% & 41.5 & 46.1 & 53.1 & 33.9 & 43.7 & 75.0 \\
\method{FastVID}{fastvid}{NeurIPS'25}        & 1.1 & 2.5\% & 1.5\% & 48.0 & 48.7 & 58.9 & \underline{36.8} & 48.1 & 82.5 \\
\method{EarlyTom}{earlytom}{CVPR'26}         & 1.0 & 2.3\% & 1.5\% & 46.9 & 44.4 & 58.9 & 33.9 & 46.0 & 78.9 \\
\method{HoliTom}{holitom}{NeurIPS'25}        & 1.0 & 2.3\% & 1.5\% & \underline{51.1} & \underline{50.0} & \underline{60.6} & 34.5 & \underline{49.1} & \underline{84.2} \\
\rowcolor{blue!6} \textbf{Ours}\learned{} (96)          & 1.1 & 2.5\% & 1.5\% & \textbf{53.9}\gain{2.8} & \textbf{51.8}\gain{1.8} & \textbf{67.9}\gain{7.3} & \textbf{46.0}\gain{9.2} & \textbf{54.9}\gain{5.8} & \textbf{94.2} \\
\bottomrule
\end{tabular}}
\end{table*}

\subsection{Training Details}
\label{sec:training}

Both stages are trained on LLaVA-Video-178K~\cite{llavavideo}, using cached features of the frozen SigLIP-so400m~\cite{siglip} encoder for 32 uniformly sampled frames. We use $N=64$ \TIV{} tokens and $S=8$ \TV{} slots per frame, so the budgets $k\in\{1,2,4,8\}$ give 96, 128, 192 and 320 tokens (1.5--5\% retention); the compressor has four blocks of width $D=768$. Stage~1 trains the compressor (38.75M parameters) and decoder on about 60k clips for 12k steps (batch size 32, AdamW, learning rate $3\times10^{-4}$). Stage~2 aligns the compressed tokens with LLaVA-OneVision-7B (LLaVA-OV-7B)~\cite{llavaov}, whose vision encoder and LLM stay frozen: the projector (15.63M parameters) is trained alone for 3k steps, then jointly with the compressor for 2k steps, on captions and question-answer pairs of about 74k videos, with every sample trained at all four budgets. Training takes 6 H100 GPU-hours in total (1 for Stage~1, 5 for Stage~2). No training video appears in the evaluation benchmarks, as verified by video ID. Further hyperparameters are given in the supplementary material, and code will be made publicly available.

\subsection{Experimental Settings}
\label{sec:settings}

\noindent\textbf{Benchmarks.}
We evaluate on four widely used video understanding benchmarks. MVBench~\cite{mvbench} and Video-MME~\cite{videomme} are comprehensive benchmarks covering diverse tasks, scenes and video durations. TempCompass~\cite{tempcompass} and TVBench~\cite{tvbench} target temporal understanding: TempCompass probes action, speed, direction, order and attribute change, and TVBench is designed so that its questions cannot be answered from a single frame or from the text alone, but require reasoning across frames.

\noindent\textbf{Baselines.}
Existing token reduction methods are typically evaluated at 10--30\% retention, where they are already close to lossless; HoliTom, for instance, retains 99.1\% of the full model's performance at 10\% retention and exceeds it at 25\%~\cite{holitom}. We therefore compare at extreme retention ratios of at most 5\%, where they degrade. We compare with four recent state-of-the-art training-free methods described in \cref{sec:related}, VisionZip~\cite{visionzip}, FastVID~\cite{fastvid}, HoliTom~\cite{holitom} and EarlyTom~\cite{earlytom}, which we run from their official code under our evaluation setup, and additionally report the published results of Du~\etal~\cite{du2026unified} ($^\dagger$). As a learned counterpart, we compare with FlexSelect~\cite{flexselect}, the only learned method we found that reduces tokens for a frozen Video-LLM rather than fully fine-tuning it.

\noindent\textbf{Implementation details.}
Following common practice~\cite{holitom,du2026unified}, we use LLaVA-OV-7B with 32 input frames (196 tokens per frame, 6,272 in total) as our main model, and LLaVA-Video-7B~\cite{llavavideo} with 32 frames to evaluate generalization. All benchmarks are evaluated with LMMs-Eval~\cite{lmmseval,lmmsevalsoftware} using greedy decoding, and Video-MME without subtitles. For TempCompass, we report the mean over the multiple-choice, yes/no and caption-matching formats. For TVBench, we use its official scoring and report the macro average over its nine publicly available tasks, excluding Action Antonym, whose videos require a separate license. Following~\cite{holitom,earlytom,du2026unified}, we report the FLOPs of LLM prefilling. Latency is measured on one NVIDIA A100-80GB GPU with batch size 1, averaging 10 runs after 2 warm-up runs, with each stage timed between CUDA-synchronized boundaries using the NVIDIA Nsight Systems profiler.

\begin{table}[t]
\centering
\caption{\textbf{Cross-backbone comparison on LLaVA-Video-7B}, reusing the Stage-1 compressor of LLaVA-OV-7B. Retention is relative to 6,720 visual tokens; the 1.9\% and 4.8\% budgets are in the supplementary material. MVB, VMME, TC, TVB: MVBench, Video-MME, TempCompass, TVBench. Notation as in \cref{tab:main}.}
\label{tab:cross-backbone}
\setlength{\tabcolsep}{2.5pt}
\resizebox{\linewidth}{!}{%
\begin{tabular}{lcccccr}
\toprule
\textbf{Method} & \textbf{FLOPs (T)}$\downarrow$ & \textbf{MVB} & \textbf{VMME} & \textbf{TC} & \textbf{TVB} & \textbf{Avg.}$\uparrow$ \\
\midrule
\rowcolor{gray!15} LLaVA-Video-7B & 45.1 & 61.7 & 63.9 & 71.6 & 46.5 & 60.9 \\
\midrule
\multicolumn{7}{l}{\textit{Retention 2.9\% (192 tokens)}} \\
VisionZip~\cite{visionzip}            & 1.6 & 45.3 & 48.7 & 58.3 & 34.3 & 46.7 \\
FastVID~\cite{fastvid}                & 1.6 & \underline{56.9} & 55.5 & 64.0 & \underline{41.1} & \underline{54.4} \\
HoliTom~\cite{holitom}                & 1.4 & 55.5 & 54.9 & \underline{65.9} & 40.3 & 54.2 \\
FlexSelect\learned~\cite{flexselect}  & 1.6 & 54.9 & \textbf{56.5} & 62.7 & 36.8 & 52.7 \\
\rowcolor{blue!6} \textbf{Ours}\learned{} & 1.6 & \textbf{57.1}\gain{0.2} & \underline{55.7} & \textbf{70.6}\gain{4.7} & \textbf{46.5}\gain{5.4} & \textbf{57.5}\gain{3.1} \\
\midrule
\multicolumn{7}{l}{\textit{Retention 1.4\% (96 tokens)}} \\
VisionZip~\cite{visionzip}            & 1.1 & 43.8 & 47.7 & 57.5 & 34.9 & 46.0 \\
FastVID~\cite{fastvid}                & 1.1 & 51.5 & 51.5 & 60.3 & 36.1 & 49.9 \\
HoliTom~\cite{holitom}                & 1.0 & \underline{52.8} & 52.5 & \underline{64.1} & \underline{38.5} & \underline{52.0} \\
FlexSelect\learned~\cite{flexselect}  & 1.1 & 52.2 & \textbf{54.5} & 60.6 & 36.0 & 50.8 \\
\rowcolor{blue!6} \textbf{Ours}\learned{} & 1.1 & \textbf{55.5}\gain{2.7} & \underline{54.0} & \textbf{69.5}\gain{5.4} & \textbf{45.6}\gain{7.1} & \textbf{56.2}\gain{4.2} \\
\bottomrule
\end{tabular}}
\end{table}

\begin{table}[t]
\centering
\caption{\textbf{Training versus compressor} at 128 tokens: pooling and our Stage-1 compressor under the same projector training.}
\label{tab:train}
\setlength{\tabcolsep}{3.5pt}
\resizebox{\linewidth}{!}{%
\begin{tabular}{llccccc}
\toprule
\textbf{Visual tokens} & \textbf{Training} & \textbf{MVB} & \textbf{VMME} & \textbf{TC} & \textbf{TVB} & \textbf{Avg.} \\
\midrule
$2{\times}2$ pooling            & none      & 44.9 & 47.3 & 56.8 & 34.8 & 45.9 \\
$2{\times}2$ pooling            & projector & 49.1 & 49.4 & 64.8 & 42.7 & 51.5 \\
Stage-1 compressor              & projector & \underline{51.4} & \underline{50.6} & \underline{66.6} & \underline{45.1} & \underline{53.4} \\
\rowcolor{blue!6} Stage-1 compressor (\textbf{Ours}) & + joint   & \textbf{54.2} & \textbf{52.5} & \textbf{68.3} & \textbf{46.4} & \textbf{55.4} \\
\bottomrule
\end{tabular}}
\end{table}

\begin{table}[t]
\centering
\caption{\textbf{Factorization} at 96 tokens. \TIV{}/\TV{} only: one token type masked at inference; w/o residual: raw \TV{} input; Blind: no video.}
\label{tab:design}
\setlength{\tabcolsep}{3.5pt}
\resizebox{\linewidth}{!}{%
\begin{tabular}{llccccc}
\toprule
\textbf{Compressor} & \textbf{Tokens} & \textbf{MVB} & \textbf{VMME} & \textbf{TC} & \textbf{TVB} & \textbf{Avg.} \\
\midrule
\rowcolor{blue!6} Factorized (\textbf{Ours}) & \TIV{}+\TV{} & \textbf{53.9} & \textbf{51.8} & \textbf{67.9} & \underline{46.0} & \textbf{54.9} \\
 & \TIV{} only & 48.5 & 50.4 & 61.9 & 37.9 & 49.7 \\
 & \TV{} only  & 49.2 & 46.5 & 64.4 & 42.8 & 50.7 \\
\midrule
Factorized, w/o residual & \TIV{}+\TV{} & 50.2 & 50.2 & 63.5 & \textbf{48.0} & \underline{53.0} \\
Unfactorized & untyped & \underline{51.0} & \underline{50.7} & \underline{65.4} & 43.3 & 52.6 \\
Blind & \na & 38.6 & 41.0 & 50.4 & 31.7 & 40.4 \\
\bottomrule
\end{tabular}}
\end{table}

\subsection{Main Results}
\label{sec:main-results}
\noindent\textbf{Comparison with state-of-the-art methods.}
At matched retention ratios (\cref{tab:main}), our method achieves the best average score at every ratio, retaining 94.2--96.6\% of the full model's performance with 1.5--5\% of the visual tokens, and it degrades gracefully: from 5\% to 1.5\% retention, its average drops by only 1.4 points, against 5.2 for HoliTom, the strongest baseline. On the comprehensive benchmarks, our method is competitive at 5\% and leads at 1.5--3\% retention by 0.5--2.8 points. At 5\%, Du~\etal\ lead on MVBench and Video-MME, and FastVID and HoliTom on Video-MME. These methods pass original encoder tokens, which preserve fine spatial detail, and HoliTom and Du~\etal\ further reduce tokens inside the LLM with question-aware attention, targeting the retained detail at what is asked; our tokens are computed once per video, independently of the question. As the budget shrinks, less detail is left to target, and our learned representation takes the lead.

The largest differences appear on the temporal benchmarks. Our method retains 97.5--99.1\% of the full model's accuracy on TempCompass and TVBench at every ratio and surpasses the second-best method by 3.7--7.3 and 3.5--9.2 points, respectively. The training-free methods, in contrast, approach chance on TVBench: at 1.5\% retention, HoliTom keeps only 19\% of the full model's accuracy above chance (31.5\%~\cite{tvbenchanalysis}), compared with 92\% for ours. VisionZip compresses each frame independently, keeping about three tokens per frame at 1.5\% retention without modeling change across frames, while FastVID, HoliTom and EarlyTom merge increasingly dissimilar frames at extreme budgets, keeping their shared content but discarding the per-frame deviations (\cref{eq:merge}) on which order and state-change questions depend. Appearance survives this merging, which is why these methods degrade much less on the comprehensive benchmarks. Our compressor instead represents shared content once in \TIV{} tokens, so that every frame keeps dedicated \TV{} tokens that encode only what changes in it, even when each frame has a single \TV{} token.

Even against training-free methods at moderate retention, our model at 2\% (TempCompass/TVBench: 68.3/46.4) remains above HoliTom at 10\% (67.5/44.6), which uses 5$\times$ more tokens, and is matched only at 20\% retention, with about 10$\times$ more tokens, by VisionZip (68.8/46.4) and FastVID (67.9/47.1). In the extreme regime, preserving temporal information therefore depends on what the tokens represent, not only on which tokens are kept.

\noindent\textbf{Cross-backbone generalization.}
We transfer our compressor to LLaVA-Video-7B. Because Stage~1 learns which visual information to keep independently of the LLM, we reuse the Stage-1 compressor unchanged and retrain only Stage~2 (\cref{sec:stage2}), which takes 2 H100 GPU-hours. As shown in \cref{tab:cross-backbone}, the results follow the same pattern as on LLaVA-OV-7B: across all four budgets, our method achieves the best average score, retains 92.3--94.7\% of the full model's performance, and leads on both temporal benchmarks, matching or exceeding the full model on TVBench at 1.9--4.8\% retention. FlexSelect, the learned counterpart, selects original tokens conditioned on the question, so selection is repeated for every query; its selector has 0.5B parameters, over 10$\times$ more than our compressor, and is trained for each target model with that model's attention as supervision. Question-guided selection gives it the best Video-MME score at every budget, as Video-MME questions often concern a short part of a long video, but it does not preserve temporal information: its TVBench accuracy stays within 4.5--6.9 points of chance.

\begin{figure*}[t]
\centering
\includegraphics[width=\textwidth]{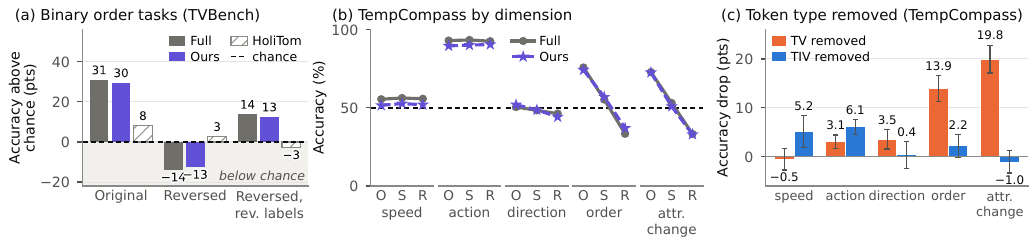}
\caption{\textbf{Temporal order is preserved and carried by \TV{} tokens.} \textbf{(a)}~Binary TVBench order tasks; the last group scores reversed frames against the reversed answer. \textbf{(b)}~TempCompass per dimension with original (O), shuffled (S) and reversed (R) frames. Dashed: chance in (a); 50\% in (b), the chance level of its two binary formats. \textbf{(c)}~Accuracy drop when \TV{} or \TIV{} tokens are removed (95\% intervals).}
\label{fig:order}
\end{figure*}

\subsection{Ablation Studies}
\label{sec:ablations}

\noindent\textbf{Controls.}
Our method is trained while the baselines in \cref{tab:main} are not, so \cref{tab:train,tab:design} separate the effect of training from that of the compressor and its design.

\noindent\textit{Training versus compressor} (\cref{tab:train}). We replace the compressor with $2{\times}2$ average pooling of each frame's SigLIP features and train the same projector on the same data and schedule. Trained pooling reaches 51.5, 5.6 points above untrained pooling. Adapting the LLM input to compact per-frame tokens thus matters on its own. With the same projector training, our Stage-1 tokens reach 53.4 (+1.9, $p<0.001$, paired bootstrap), significant on MVBench, TempCompass and TVBench, and joint tuning adds about 2 points.

\noindent\textit{Factorization and residual} (\cref{tab:design}).
At 96 tokens, the factorized compressor exceeds an otherwise identical unfactorized one by 2.3 points on average, significantly on MVBench (+2.9) and TVBench (+2.7; +3.7 micro). Feeding \TV{} queries raw frame features instead of mean-subtracted ones lowers the average to 53.0, close to the unfactorized level (52.6), with the largest losses on TempCompass ($-4.4$) and MVBench ($-3.7$); TVBench remains on par within noise ($-2.0$; $-0.7$ micro). Scoped-attention factorization and residual subtraction thus have distinct, localized effects, and both contribute to the overall performance.

\noindent\textbf{Is temporal order preserved?}
To test whether the compressed tokens convey order, we shuffle or reverse the 32 input frames before the encoder (\cref{fig:order}a,b). Shuffling lowers our 96-token model by 7.5 points on TVBench and 7.6 on TempCompass, and reversal by 13.1 and 15.6. These drops are statistically indistinguishable from those of the full model (9.4 and 7.6; 15.4 and 16.0). On the binary TVBench order tasks (Action Sequence, Scene Transition), whose candidates are the two event orders~\cite{tvbench}, reversal sends both models below chance: they select the answer that is correct for the reversed video in 63.8\% (full) and 62.5\% (ours) of questions (\cref{fig:order}a). HoliTom at the same budget reaches only 58.2 with frames in order and falls to chance when reversed (52.7). On TempCompass (\cref{fig:order}b), the effect concentrates in order and attribute change: shuffling removes most of the margin over chance and reversal pushes both models below it, showing that actual temporal order is preserved.

\noindent\textbf{Which tokens carry it?}
Masking one token type at inference reveals their roles (\cref{tab:design}). Without \TV, the largest drops are on the temporal benchmarks (TempCompass $-6.0$, TVBench $-8.1$); without \TIV, the largest drop is on Video-MME ($-5.3$), whose questions depend more on scene content. Per dimension (\cref{fig:order}c), removing \TV{} costs 13.9 and 19.8 points on order and attribute change, against at most 2.2 for removing \TIV{}, which instead affects action and speed (6.1 and 5.2). In the trained model, the order-dependent dimensions of \cref{fig:order}b are thus carried by the \TV{} tokens. The masked inputs were not seen in Stage~2, so this only locates the information. Nested-budget, per-budget Stage-2 and knockout results are in the supplementary material.

\begin{figure}[t]
\centering
\includegraphics[width=0.90\linewidth]{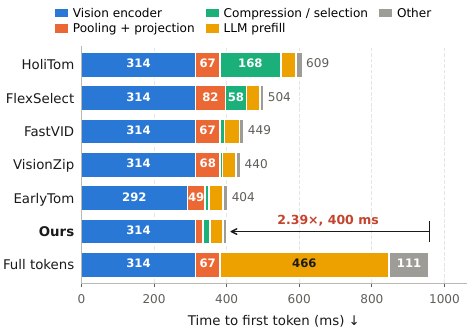}
\caption{\textbf{Time-to-first-token breakdown at 3\% retention} (192 tokens) on one A100 GPU (mean of 10 runs; 95\% CI within $\pm$10~ms).  Other: TTFT not covered by the named stages.}
\label{fig:ttft}
\end{figure}

\subsection{Efficiency Analysis}
\label{sec:efficiency}
In the time-to-first-token (TTFT) breakdown at 3\% retention (\cref{fig:ttft}; other budgets in the supplement), our method reaches 400~ms, a 2.39$\times$ speedup over the full model (958~ms, whose Other segment is mostly the reference implementation's LM head over all prompt positions), on par with EarlyTom (404~ms), the fastest training-free method, and 40--209~ms faster than the others. The difference lies in how visual features reach the LLM. LLaVA-OV projects all $32\times729$ SigLIP tokens from 1,152 to 3,584 dimensions before pooling them, so methods that compress afterwards pay this cost (67~ms); we pool and compress the 1,152-dimensional features and project only the 192 output tokens (20~ms).
\section{Conclusion}
\label{sec:conclusion}

We introduced a new perspective on preserving temporal information in Video-LLMs under extreme token compression: latent reconstruction with time-invariant tokens for shared content and time-variant tokens for per-frame change. The resulting compressor is simple and intuitive, achieves strong results on general and temporal benchmarks at ultra-low token budgets, and transfers to a new Video-LLM by retraining only the alignment stage. We hope it aids practical deployment in resource-constrained settings and opens new directions for temporally aware token compression.

{
    \small
    \bibliographystyle{ieeenat_fullname}
    \bibliography{main}
}

\clearpage
\setcounter{page}{1}
\maketitlesupplementary
\setcounter{section}{0}
\renewcommand{\thesection}{\Alph{section}}
\setcounter{table}{0}
\renewcommand{\thetable}{S\arabic{table}}
\setcounter{figure}{0}
\renewcommand{\thefigure}{S\arabic{figure}}
\setcounter{equation}{0}
\renewcommand{\theequation}{S\arabic{equation}}
\setcounter{dbltopnumber}{2}
\renewcommand{\dbltopfraction}{0.95}
\renewcommand{\dblfloatpagefraction}{0.6}
\setlength{\dblfloatsep}{16pt plus 4pt minus 2pt}
\makeatletter
\setlength{\@dblfptop}{0pt}
\setlength{\@dblfpsep}{16pt plus 4pt}
\setlength{\@dblfpbot}{0pt plus 1fil}
\makeatother

\noindent This supplementary material gives implementation details (\cref{sec:supp-impl}), extends \cref{fig:teaser} to further methods (\cref{sec:supp-teaser}), reports full results on LLaVA-Video-7B and a third backbone, Qwen2.5-VL-7B (\cref{sec:supp-backbones}), additional ablations and the statistical analysis (\cref{sec:supp-ablations}), time-to-first-token at other budgets (\cref{sec:supp-ttft}), qualitative examples (\cref{sec:supp-qual}), and limitations and future work (\cref{sec:supp-limitations}).

\section{Implementation Details}
\label{sec:supp-impl}

\subsection{Architecture}
\label{sec:supp-arch}

\Cref{tab:supp-arch} summarizes the modules. The compressor and the projector are the only modules used at inference; the decoder is discarded after Stage~1.

\begin{table}[t]
\centering
\caption{\textbf{Architecture} (LLaVA-OV-7B setting).}
\label{tab:supp-arch}
\footnotesize
\setlength{\tabcolsep}{4pt}
\begin{tabular}{@{}ll@{}}
\toprule
\multicolumn{2}{@{}l}{\textit{Compressor $E_\phi$ (38.75M parameters)}} \\
Input & 32 frames $\times$ 196 SigLIP tokens, 1,152-d \\
Input projection & linear, 1,152 $\rightarrow$ 768 \\
Blocks & 4 Perceiver-style blocks, width $D = 768$ \\
Block layers & scoped cross-attn., scoped self-attn., SwiGLU MLP \\
Normalization & pre-norm RMSNorm, QK-norm \\
Latent queries & $N = 64$ \TIV{}; $S = 8$ \TV{} slots per frame \\
Embeddings & temporal $\tau_t$, \TV{} slot embeddings \\
Budgets & $k \in \{1, 2, 4, 8\}$: 96, 128, 192, 320 tokens \\
\midrule
\multicolumn{2}{@{}l}{\textit{Decoder $D_\psi$ (Stage 1 only)}} \\
Queries & $m + s_p + \tau'_t$, one per patch $(t, p)$ \\
Attention & all \TIV{} + first $k$ \TV{} slots of frame $t$ \\
Output & 1,152-d, normalized SigLIP space \\
\midrule
\multicolumn{2}{@{}l}{\textit{Projector $g_\theta$ (15.63M parameters)}} \\
MLP & two layers, 768 $\rightarrow$ 3,584 $\rightarrow$ 3,584 \\
Embeddings & type $e_{\mathrm{TIV}}, e_{\mathrm{TV}}$; frame $f_t$ \\
\bottomrule
\end{tabular}
\end{table}

\subsection{Training}
\label{sec:supp-training}

\Cref{tab:supp-train} lists the settings of the main LLaVA-OV-7B model.

\noindent\textbf{Stage 1.} Training clips last about 60\,s and are drawn from LLaVA-Video-178K~\cite{llavavideo}; 32 frames are sampled uniformly from each clip. SigLIP features are standardized per channel with statistics of the training split, and the reconstruction target lives in the same standardized space. VICReg~\cite{vicreg} uses only its variance and covariance terms, applied within token groups rather than across the batch: the 64 \TIV{} tokens of a clip form one group and the 8 \TV{} slots of each frame another, and the two group losses are averaged.

\noindent\textbf{Stage 2.} All supervision comes from LLaVA-Video-178K's own captions, open-ended QA and multiple-choice QA. Multi-turn conversations are split into single-turn samples (at most four QA per video), and samples whose text exceeds 1,024 tokens are dropped. Prompts follow the ChatML template of LLaVA-OneVision without extra instructions, and the loss is the mean over each sample's answer tokens. Each sample is passed through the LLM at all four budgets from one compressor encoding, and the four losses are averaged with equal weight. QA makes up about 7\% of all Stage-2 samples. For LLaVA-Video-7B (\cref{tab:cross-backbone}), we use the same recipe but sample two budgets per training sample instead of all four, which halves the cost (2 H100 GPU-hours) with little loss in accuracy.

\begin{table}[t]
\centering
\caption{\textbf{Training settings} of the main LLaVA-OV-7B model.}
\label{tab:supp-train}
\footnotesize
\setlength{\tabcolsep}{3pt}
\begin{tabular}{@{}ll@{}}
\toprule
\multicolumn{2}{@{}l}{\textit{Stage 1: reconstruction (1 H100 GPU-hour)}} \\
Data & ${\sim}$60k clips, 32 frames each \\
Optimization & AdamW, lr $3 \times 10^{-4}$, batch 32, 12k steps \\
Loss & $(1 - \cos) + \mathrm{SmoothL1}$ ($\beta = 1$), \cref{eq:recloss} \\
Budget weights & $w_0 = 0.7$ (\TIV{} only), $w_k = 1$ for $k \in \mathcal{K}$ \\
VICReg & weight $\lambda = 0.1$; variance 1.0, covariance 0.04 \\
\midrule
\multicolumn{2}{@{}l}{\textit{Stage 2, common (5 H100 GPU-hours)}} \\
Batch & 32 samples per step (gradient accumulation) \\
Schedule & 3\% warmup, gradient clipping 1.0 \\
Budgets & all four per sample, equal weights \\
\midrule
\multicolumn{2}{@{}l}{\textit{Stage 2a: projector only (3k steps)}} \\
Projector & lr $2 \times 10^{-4}$, weight decay 0 \\
Compressor & frozen \\
Data mix & steps 0--2.3k: captions only \\
         & steps 2.3k--3k: caption / open QA / MC QA \\
         & \quad $= 0.5 / 0.4 / 0.1$ \\
\midrule
\multicolumn{2}{@{}l}{\textit{Stage 2b: joint (2k steps, captions only)}} \\
Projector & lr $1 \times 10^{-4}$, weight decay 0 \\
Compressor & lr $2 \times 10^{-5}$, weight decay 0.05, $\beta = (0.9, 0.95)$ \\
\bottomrule
\end{tabular}
\end{table}

\begin{figure*}[t]
  \centering
  \begin{subfigure}[t]{0.245\textwidth}
    \centering
    \includegraphics[width=\linewidth]{figures/teaser.pdf}
    \caption{HoliTom~\cite{holitom}}
    \label{fig:supp-teaser-holitom}
  \end{subfigure}\hfill
  \begin{subfigure}[t]{0.245\textwidth}
    \centering
    \includegraphics[width=\linewidth]{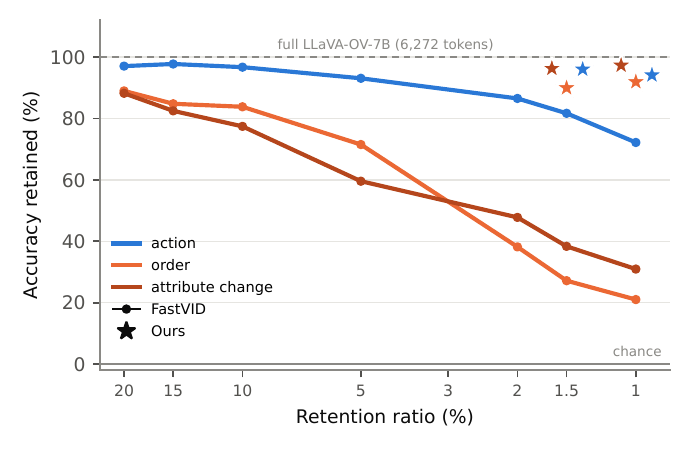}
    \caption{FastVID~\cite{fastvid}}
    \label{fig:supp-teaser-fastvid}
  \end{subfigure}\hfill
  \begin{subfigure}[t]{0.245\textwidth}
    \centering
    \includegraphics[width=\linewidth]{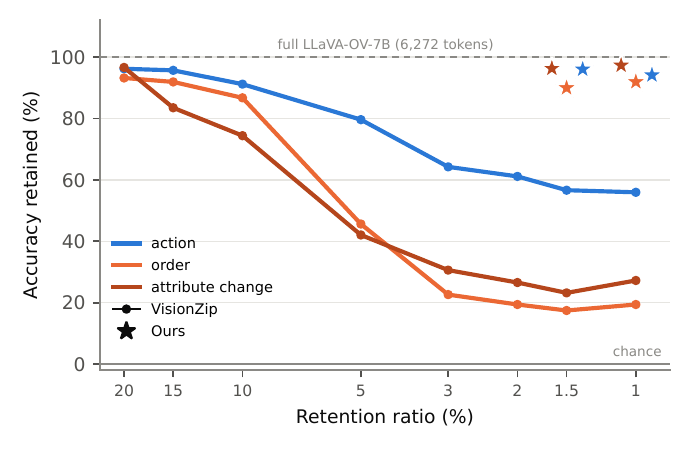}
    \caption{VisionZip~\cite{visionzip}}
    \label{fig:supp-teaser-visionzip}
  \end{subfigure}\hfill
  \begin{subfigure}[t]{0.245\textwidth}
    \centering
    \includegraphics[width=\linewidth]{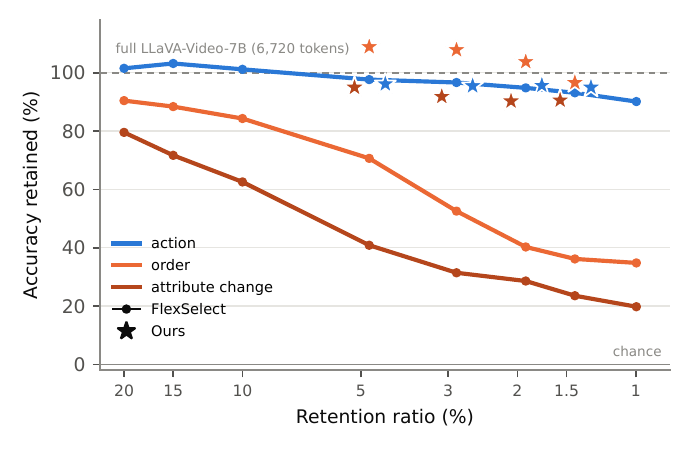}
    \caption{FlexSelect~\cite{flexselect}}
    \label{fig:supp-teaser-flexselect}
  \end{subfigure}
  \caption{\textbf{Temporal collapse is shared across methods.} TempCompass accuracy retained per dimension as the retention ratio decreases, on LLaVA-OV-7B (FlexSelect on LLaVA-Video-7B, the backbone it was trained for). Stars ({\small$\bigstar$}) mark our method.}
  \label{fig:supp-teaser}
\end{figure*}

\begin{table*}[t]
\centering
\caption{\textbf{Comparison on LLaVA-Video-7B} at all four budgets. Our Stage-1 compressor is reused from LLaVA-OV-7B and only Stage~2 is retrained. Retention is relative to the 6,720 visual tokens of LLaVA-Video-7B (32 frames, $14\times15$ tokens per frame). Notation as in \cref{tab:main}.}
\label{tab:cross-backbone-full}
\setlength{\tabcolsep}{5pt}
\resizebox{\textwidth}{!}{%
\begin{tabular}{lcccccccrr}
\toprule
\multirow{2}{*}{\textbf{Method}} & \textbf{FLOPs} & \textbf{FLOPs} & \textbf{Retention} &
\multirow{2}{*}{\textbf{MVBench}} & \multirow{2}{*}{\textbf{Video-MME}} & \multirow{2}{*}{\textbf{TempCompass}} & \multirow{2}{*}{\textbf{TVBench}} &
\multicolumn{2}{c}{\textbf{Avg.}} \\
\cmidrule(lr){9-10}
& \textbf{(T)}$\downarrow$ & \textbf{Ratio}$\downarrow$ & \textbf{Ratio} & & & & & \textbf{Score}$\uparrow$ & \textbf{\%}$\uparrow$ \\
\midrule
\rowcolor{gray!15} LLaVA-Video-7B & 45.1 & 100\% & 100\% & 61.7 & 63.9 & 71.6 & 46.5 & 60.9 & 100.0 \\
\midrule
\method{VisionZip}{visionzip}{CVPR'25}            & 2.3 & 5.0\% & 4.8\% & 48.0 & 51.8 & 62.1 & 37.4 & 49.8 & 81.8 \\
\method{FastVID}{fastvid}{NeurIPS'25}             & 2.3 & 5.0\% & 4.8\% & \textbf{58.5} & \underline{57.4} & 66.0 & 42.2 & 56.0 & 92.0 \\
\method{HoliTom}{holitom}{NeurIPS'25}             & 2.0 & 4.4\% & 4.8\% & \underline{57.8} & 56.9 & \underline{67.9} & \underline{43.5} & \underline{56.5} & \underline{92.8} \\
\method{FlexSelect\learned}{flexselect}{NeurIPS'25} & 2.3 & 5.0\% & 4.8\% & 56.2 & \textbf{57.9} & 64.8 & 38.4 & 54.3 & 89.2 \\
\rowcolor{blue!6} \textbf{Ours}\learned{} (320)   & 2.3 & 5.0\% & 4.8\% & 56.9 & 55.9 & \textbf{70.9}\gain{3.0} & \textbf{47.1}\gain{3.6} & \textbf{57.7}\gain{1.2} & \textbf{94.7} \\
\midrule
\method{VisionZip}{visionzip}{CVPR'25}            & 1.6 & 3.5\% & 2.9\% & 45.3 & 48.7 & 58.3 & 34.3 & 46.7 & 76.7 \\
\method{FastVID}{fastvid}{NeurIPS'25}             & 1.6 & 3.5\% & 2.9\% & \underline{56.9} & 55.5 & 64.0 & \underline{41.1} & \underline{54.4} & \underline{89.3} \\
\method{HoliTom}{holitom}{NeurIPS'25}             & 1.4 & 3.1\% & 2.9\% & 55.5 & 54.9 & \underline{65.9} & 40.3 & 54.2 & 89.0 \\
\method{FlexSelect\learned}{flexselect}{NeurIPS'25} & 1.6 & 3.5\% & 2.9\% & 54.9 & \textbf{56.5} & 62.7 & 36.8 & 52.7 & 86.5 \\
\rowcolor{blue!6} \textbf{Ours}\learned{} (192)   & 1.6 & 3.5\% & 2.9\% & \textbf{57.1}\gain{0.2} & \underline{55.7} & \textbf{70.6}\gain{4.7} & \textbf{46.5}\gain{5.4} & \textbf{57.5}\gain{3.1} & \textbf{94.4} \\
\midrule
\method{VisionZip}{visionzip}{CVPR'25}            & 1.2 & 2.7\% & 1.9\% & 44.9 & 48.7 & 57.7 & 35.2 & 46.6 & 76.5 \\
\method{FastVID}{fastvid}{NeurIPS'25}             & 1.2 & 2.7\% & 1.9\% & \underline{54.8} & 53.6 & 62.8 & 38.2 & 52.4 & 86.0 \\
\method{HoliTom}{holitom}{NeurIPS'25}             & 1.1 & 2.5\% & 1.9\% & 54.2 & 53.6 & \underline{64.9} & \underline{38.8} & \underline{52.9} & \underline{86.9} \\
\method{FlexSelect\learned}{flexselect}{NeurIPS'25} & 1.2 & 2.7\% & 1.9\% & 52.8 & \textbf{55.7} & 61.6 & 36.6 & 51.7 & 84.9 \\
\rowcolor{blue!6} \textbf{Ours}\learned{} (128)   & 1.2 & 2.7\% & 1.9\% & \textbf{56.1}\gain{1.3} & \underline{54.6} & \textbf{70.2}\gain{5.3} & \textbf{46.8}\gain{8.0} & \textbf{56.9}\gain{4.0} & \textbf{93.4} \\
\midrule
\method{VisionZip}{visionzip}{CVPR'25}            & 1.1 & 2.3\% & 1.4\% & 43.8 & 47.7 & 57.5 & 34.9 & 46.0 & 75.5 \\
\method{FastVID}{fastvid}{NeurIPS'25}             & 1.1 & 2.3\% & 1.4\% & 51.5 & 51.5 & 60.3 & 36.1 & 49.9 & 81.9 \\
\method{HoliTom}{holitom}{NeurIPS'25}             & 1.0 & 2.2\% & 1.4\% & \underline{52.8} & 52.5 & \underline{64.1} & \underline{38.5} & \underline{52.0} & \underline{85.4} \\
\method{FlexSelect\learned}{flexselect}{NeurIPS'25} & 1.1 & 2.3\% & 1.4\% & 52.2 & \textbf{54.5} & 60.6 & 36.0 & 50.8 & 83.4 \\
\rowcolor{blue!6} \textbf{Ours}\learned{} (96)    & 1.1 & 2.3\% & 1.4\% & \textbf{55.5}\gain{2.7} & \underline{54.0} & \textbf{69.5}\gain{5.4} & \textbf{45.6}\gain{7.1} & \textbf{56.2}\gain{4.2} & \textbf{92.3} \\
\bottomrule
\end{tabular}}
\end{table*}

\subsection{Computational Cost Estimation}
\label{sec:supp-flops}

Following~\cite{holitom,earlytom,du2026unified}, we count the FLOPs of the LLM for prefilling and for decoding $R$ tokens:
\begin{equation}
\begin{split}
\mathrm{FLOPs} = \sum_{i=1}^{L} \Big[ & \big(4 n_i d^2 + 2 n_i^2 d + 2 n_i d m\big) \\
& + R \Big(4 d^2 + 2 d m + 2\big(d n_i + \tfrac{d}{2}(R + 1)\big)\Big) \Big],
\end{split}
\label{eq:flops}
\end{equation}
where $L = 28$ is the number of layers, $n_i$ the number of tokens entering layer $i$ (visual and text), $d = 3{,}584$ the hidden size, $m = 18{,}944$ the FFN intermediate size, and $R = 100$ the number of generated tokens. For methods that reduce tokens before the LLM, $n_i$ is the same for all layers; for methods that also merge inside the LLM (HoliTom), $n_i$ decreases with depth. The FLOPs ratio is relative to the full model.

\subsection{Benchmarks}
\label{sec:supp-benchmarks}

\begin{figure*}[t]
  \centering
  \includegraphics[width=\textwidth]{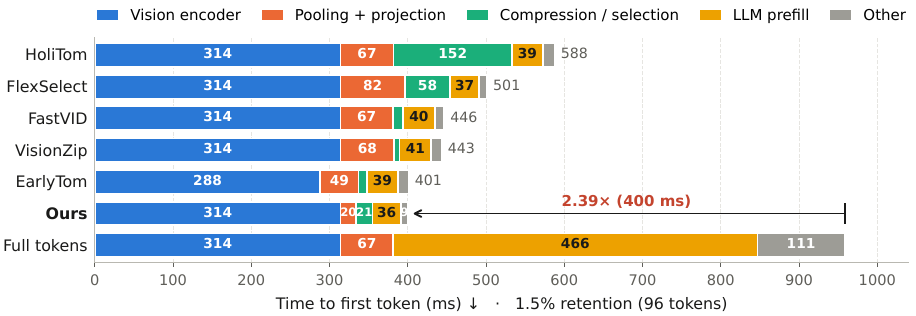}\\[4pt]
  \includegraphics[width=\textwidth]{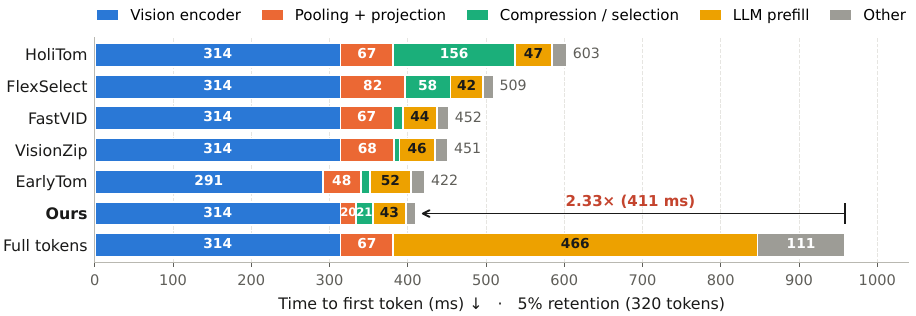}
  \caption{\textbf{Time-to-first-token breakdown} at 1.5\% (top) and 5\% (bottom) retention on one A100 GPU, measured as in \cref{fig:ttft}.}
  \label{fig:supp-ttft}
\end{figure*}

\begin{table}[t]
\centering
\caption{\textbf{Comparison on Qwen2.5-VL-7B} (64 frames, $392\times392$, 6,272 visual tokens). Notation as in \cref{tab:main,tab:cross-backbone}.}
\label{tab:supp-qwen}
\setlength{\tabcolsep}{2.5pt}
\resizebox{\linewidth}{!}{%
\begin{tabular}{lcccccr}
\toprule
\textbf{Method} & \textbf{MVB} & \textbf{VMME} & \textbf{TC} & \textbf{TVB} & \textbf{Avg.}$\uparrow$ & \textbf{\%}$\uparrow$ \\
\midrule
\rowcolor{gray!15} Qwen2.5-VL-7B & 66.4 & 62.6 & 76.4 & 52.3 & 64.4 & 100.0 \\
\midrule
\multicolumn{7}{l}{\textit{Retention 3\% (192 tokens)}} \\
VisionZip~\cite{visionzip}            & 57.6 & 54.0 & 67.3 & 40.3 & 54.8 & 85.0 \\
FastVID~\cite{fastvid}                & 58.0 & 51.4 & 67.7 & 42.5 & 54.9 & 85.2 \\
HoliTom~\cite{holitom}                & \underline{60.4} & 53.1 & 69.1 & \underline{45.3} & 57.0 & 88.5 \\
FlexSelect\learned~\cite{flexselect}  & \underline{60.4} & \textbf{57.8} & \underline{69.4} & 41.6 & \underline{57.3} & \underline{88.9} \\
\rowcolor{blue!6} \textbf{Ours}\learned{} & \textbf{60.7}\gain{0.3} & \underline{57.3} & \textbf{71.8}\gain{2.4} & \textbf{47.2}\gain{1.9} & \textbf{59.2}\gain{1.9} & \textbf{91.9} \\
\midrule
\multicolumn{7}{l}{\textit{Retention 1.5\% (96 tokens)}} \\
VisionZip~\cite{visionzip}            & 54.9 & 51.7 & 64.1 & 37.6 & 52.1 & 80.8 \\
FastVID~\cite{fastvid}                & 55.3 & 49.6 & 64.2 & 38.9 & 52.0 & 80.7 \\
HoliTom~\cite{holitom}                & 57.0 & 49.7 & 65.4 & \underline{41.3} & 53.3 & 82.8 \\
FlexSelect\learned~\cite{flexselect}  & \underline{57.9} & \textbf{55.7} & \underline{65.6} & 36.6 & \underline{54.0} & \underline{83.8} \\
\rowcolor{blue!6} \textbf{Ours}\learned{} & \textbf{58.9}\gain{1.0} & \underline{54.8} & \textbf{70.5}\gain{4.9} & \textbf{46.8}\gain{5.5} & \textbf{57.8}\gain{3.8} & \textbf{89.7} \\
\bottomrule
\end{tabular}}
\end{table}

\begin{table}[t]
\centering
\caption{\textbf{Nested budgets and Stage-2 training} on LLaVA-OV-7B. (a)~Single: trained for one token count; Nested: budget $k$ of our model. (b)~Average over the four benchmarks of \cref{tab:main}.}
\label{tab:supp-ablations}
\footnotesize
\begin{subtable}[t]{\linewidth}
\centering
\caption{Nested vs.\ single-budget.}
\label{tab:nested}
\setlength{\tabcolsep}{5pt}
\begin{adjustbox}{max width=\linewidth}
\begin{tabular}{llccc}
\toprule
\textbf{Ret.} & \textbf{Compressor} & \textbf{MVB} & \textbf{VMME} & \textbf{TC} \\
\midrule
\multirow{2}{*}{1.5\%} & Single (96)        & 53.8 & \textbf{52.9} & \textbf{68.3} \\
                       & Nested, $k{=}1$ (96)  & \textbf{53.9} & 51.8 & 67.9 \\
\midrule
\multirow{2}{*}{2\%}   & Single (125)       & 54.0 & \textbf{52.7} & \textbf{68.3} \\
                       & Nested, $k{=}2$ (128) & \textbf{54.2} & 52.5 & \textbf{68.3} \\
\bottomrule
\end{tabular}
\end{adjustbox}
\end{subtable}\par\vspace{6pt}
\begin{subtable}[t]{\linewidth}
\centering
\caption{Stage 2, per budget.}
\label{tab:stage2}
\setlength{\tabcolsep}{5pt}
\begin{adjustbox}{max width=\linewidth}
\begin{tabular}{lcccc}
\toprule
\textbf{Stage 2} & \textbf{96} & \textbf{128} & \textbf{192} & \textbf{320} \\
\midrule
Proj.\ only & 53.0 & 53.4 & 54.1 & 54.2 \\
+ joint     & \textbf{54.9} & \textbf{55.4} & \textbf{55.8} & \textbf{56.3} \\
\bottomrule
\end{tabular}
\end{adjustbox}
\end{subtable}
\end{table}

\noindent\textbf{MVBench}~\cite{mvbench} contains 20 tasks with 200 multiple-choice questions each (4,000 in total), built mostly by converting static image tasks into tasks that require a short video, \eg action order, moving direction, object interaction, counting, scene transition and character order. It mixes appearance and temporal questions on short clips.

\noindent\textbf{Video-MME}~\cite{videomme} contains 2,700 multiple-choice questions on 900 videos from six domains, split into short ($<$2\,min), medium (4--15\,min) and long (30--60\,min) videos. Its questions cover perception, recognition, counting and reasoning, and many concern a short part of a long video. We evaluate without subtitles.

\noindent\textbf{TempCompass}~\cite{tempcompass} targets temporal perception along five dimensions: action, speed, direction, event order and attribute change. Videos are paired with altered versions (\eg reversed or sped up) so that questions cannot be answered from appearance alone. We use its multiple-choice, yes/no and caption-matching formats and report their mean.

\noindent\textbf{TVBench}~\cite{tvbench} is designed so that its questions cannot be answered from a single frame or from the text alone. We use its nine publicly available tasks (2,205 questions): action count, object count, action localization, action sequence, egocentric sequence, moving direction, object shuffle, scene transition and unexpected action; Action Antonym is excluded because its videos require a separate license. The official score is the macro average over tasks, and chance is 31.5\%~\cite{tvbenchanalysis}.

\section{Temporal Collapse Across Methods}
\label{sec:supp-teaser}

\begin{table*}[t]
\centering
\caption{\textbf{Paired bootstrap for \cref{tab:train,tab:design}.} $\Delta$ = variant $-$ ours, with its 95\% interval (10,000 resamples of the questions, stratified by task, with each benchmark's official score recomputed per resample).}
\label{tab:supp-bootstrap}
\setlength{\tabcolsep}{5pt}
\resizebox{\textwidth}{!}{%
\begin{tabular}{lccccc}
\toprule
\textbf{Comparison} & \textbf{MVBench} & \textbf{Video-MME} & \textbf{TempCompass} & \textbf{TVBench} & \textbf{Avg.} \\
\midrule
Pooling $-$ Stage-1 compressor, projector only (128) & $-2.25$ [$-3.60$, $-0.92$] & $-1.26$ [$-2.74$, $+0.22$] & $-1.81$ [$-2.80$, $-0.84$] & $-2.45$ [$-4.61$, $-0.31$] & $-1.94$ [$-2.71$, $-1.17$] \\
Unfactorized $-$ Ours (96)                           & $-2.88$ [$-4.28$, $-1.48$] & $-1.15$ [$-2.74$, $+0.48$] & $-2.52$ [$-3.69$, $-1.36$] & $-2.69$ [$-5.20$, $-0.17$] & $-2.31$ [$-3.19$, $-1.43$] \\
W/o residual $-$ Ours (96)                           & $-3.67$ [$-4.95$, $-2.40$] & $-1.59$ [$-3.04$, $-0.19$] & $-4.41$ [$-5.53$, $-3.31$] & $+1.97$ [$-0.14$, $+4.06$] & $-1.93$ [$-2.69$, $-1.18$] \\
\bottomrule
\end{tabular}}
\end{table*}

\begin{figure*}[t]
  \centering
  \begin{subfigure}[t]{0.49\textwidth}
    \centering
    \includegraphics[width=\linewidth]{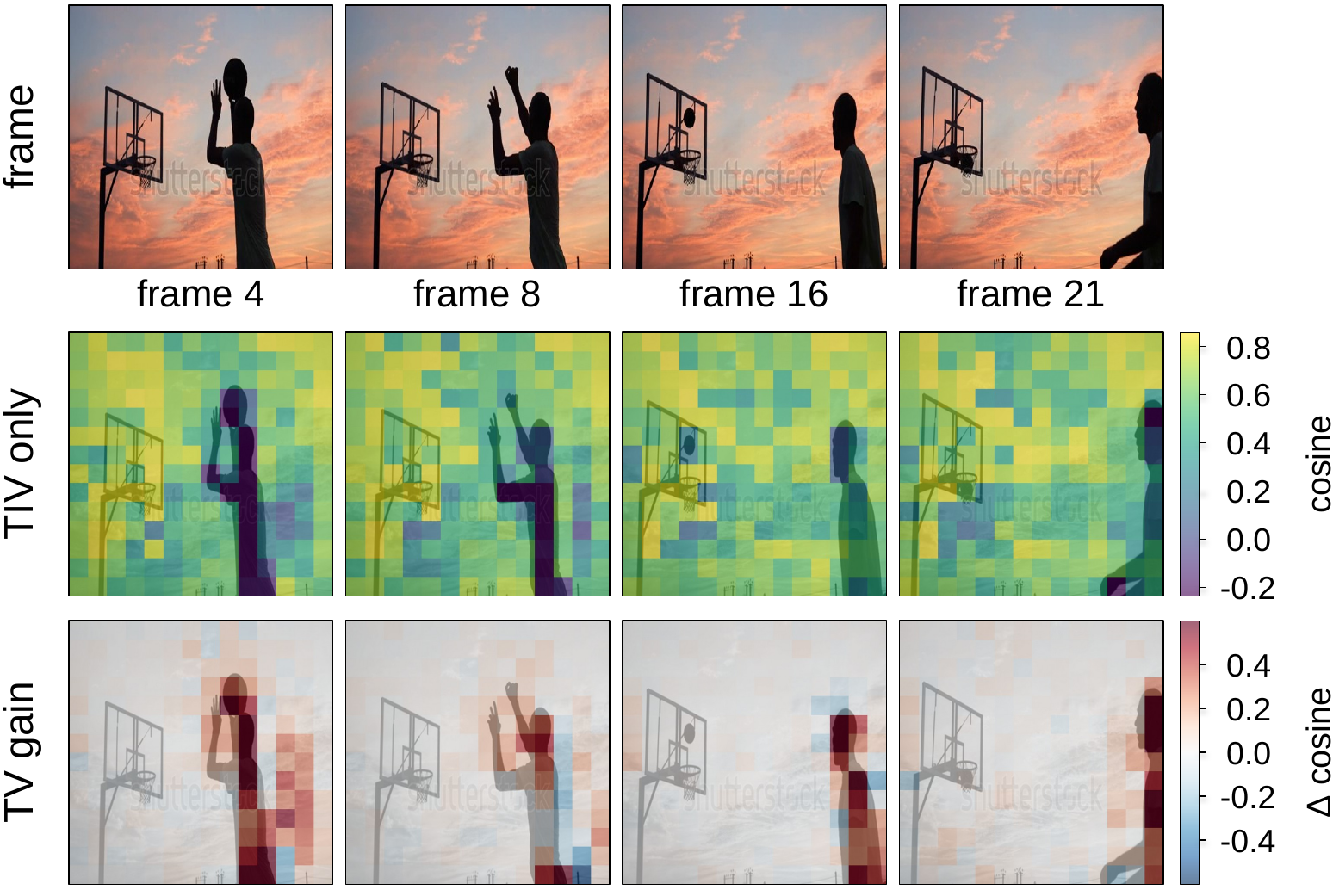}
    \caption{}
    \label{fig:supp-recon-a}
  \end{subfigure}\hfill
  \begin{subfigure}[t]{0.49\textwidth}
    \centering
    \includegraphics[width=\linewidth]{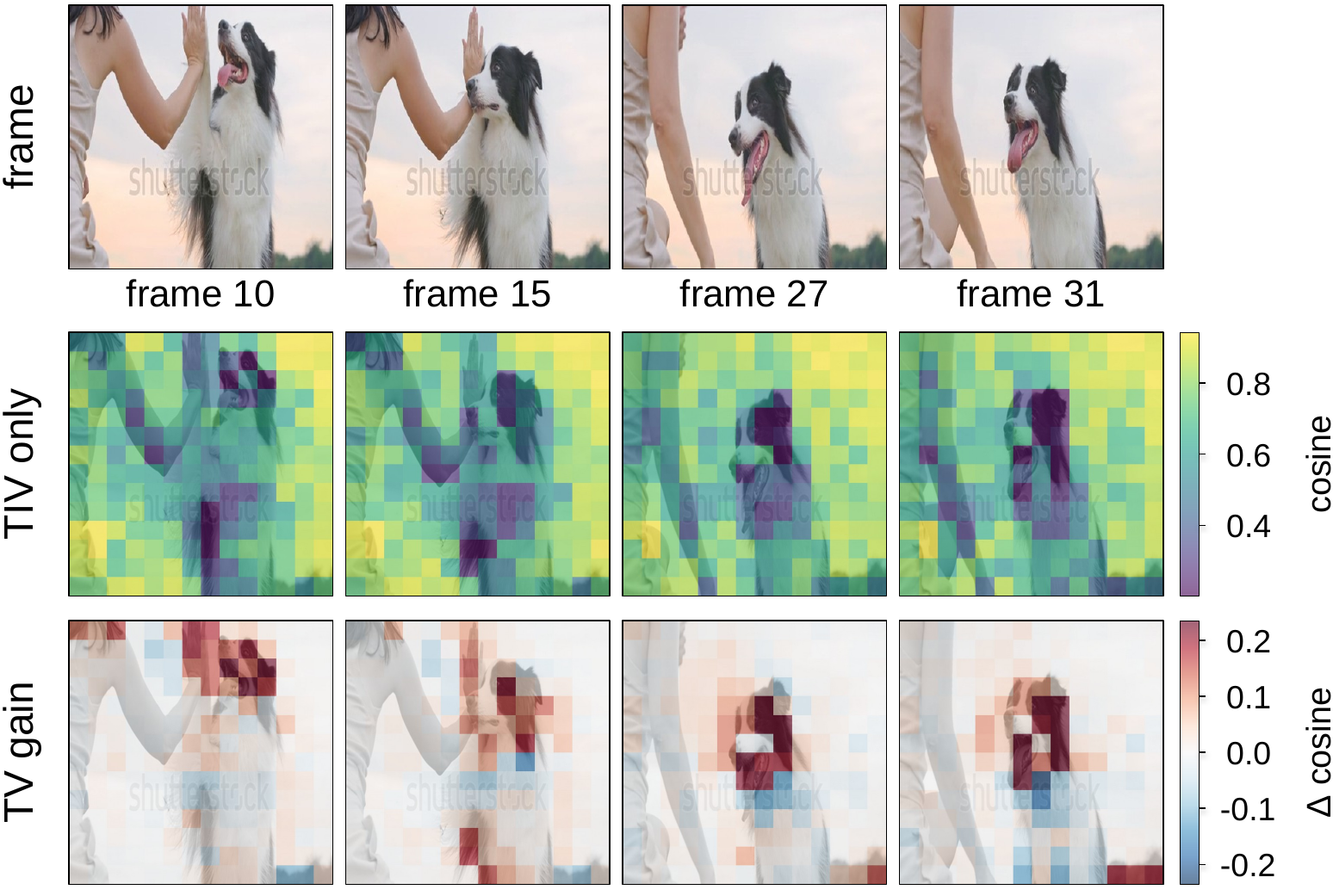}
    \caption{}
    \label{fig:supp-recon-b}
  \end{subfigure}
  \caption{\textbf{Learned \TIV/\TV{} factorization on further clips.} Rows as in \cref{fig:recon}: sampled frames, per-patch cosine similarity between the \TIV-only reconstruction and the original features, and gain from adding the frame's \TV{} tokens ($\Delta$ cosine). Color scales are set per clip.}
  \label{fig:supp-recon}
\end{figure*}

\Cref{fig:supp-teaser} repeats the analysis of \cref{fig:teaser} for three further methods. All three show the same pattern as HoliTom. As retention decreases, accuracy on action degrades more slowly, whereas order and attribute change, which require relating frames, drop sharply. This holds for the question-guided, learned FlexSelect as well as for the training-free methods, while our method (stars) stays close to the full model on all three dimensions.

\section{Additional Backbones}
\label{sec:supp-backbones}

\subsection{LLaVA-Video-7B}
\label{sec:supp-cross}

\Cref{tab:cross-backbone-full} reports all four budgets; \cref{tab:cross-backbone} in the main paper shows the 2.9\% and 1.4\% budgets. The pattern holds at every budget: our method has the best average and leads on both temporal benchmarks, while FlexSelect leads on Video-MME.

\subsection{Qwen2.5-VL-7B}
\label{sec:supp-qwen}

\noindent\textbf{Setup.} Qwen2.5-VL~\cite{qwen25vl} differs from the LLaVA models in its vision encoder, which embeds every two consecutive frames into one token per patch, and in its 2$\times$2 patch merger, an MLP that projects the visual tokens into the LLM space. We use 64 frames at $392\times392$ pixels, which gives 32 frame pairs $\times$ 196 tokens, \ie 6,272 visual tokens as for LLaVA-OV-7B, so the retention ratios match \cref{tab:main}. All methods reduce the same projected tokens, after the merger. Because the vision encoder differs, we train both stages of our compressor on Qwen2.5-VL's tokens with the recipe of \cref{sec:supp-training}, on the same 60k clips and for the two budgets $k \in \{1, 4\}$ (96 and 192 tokens), with each frame pair taking the role of a frame.

\noindent\textbf{Results.} \Cref{tab:supp-qwen} shows the same pattern as on the LLaVA backbones. Our method achieves the best average performance at both budgets and leads on TempCompass and TVBench, while FlexSelect holds a slight lead on Video-MME. This shows that our proposed method generalizes to other backbone families.

\section{Additional Ablations and Statistical Analysis}
\label{sec:supp-ablations}

\noindent\textbf{Nested budgets and Stage-2 training.} The nested model performs within about one point of compressors trained for a single budget (\cref{tab:nested}), so supporting several budgets costs little accuracy. Jointly fine-tuning the compressor after projector alignment improves the average by 1.7--2.1 points at every budget (\cref{tab:stage2}), most on MVBench (2.8--3.4 points) and least on TVBench (at most 1.3 points). The projector-only model already exceeds every training-free baseline on TVBench at all ratios and on average at 1.5--3\% retention.

\noindent\textbf{Paired bootstrap.} To test whether a difference between two models exceeds what the choice of questions alone could produce, we resample the questions with replacement 10,000 times. In each resample, questions are drawn within each task, so every task keeps its size, and the same draw is applied to both models. Each benchmark's official score is then recomputed for both, and the average over benchmarks uses one independent draw per benchmark. The 95\% interval is the 2.5th--97.5th percentile of the resampled differences. \Cref{tab:supp-bootstrap} reports the comparisons of \cref{tab:train,tab:design}, with $\Delta$ = variant $-$ ours, so negative values favor our model. The w/o-residual variant is the one positive case: it scores 2.0 points higher on TVBench, which is not significant (+0.7 with questions weighted equally, 95\% interval $[-1.0, +2.3]$). On TVBench, the unfactorized compressor is also 3.7 points lower with questions weighted equally.

\noindent\textbf{Frame-order test.} \Cref{tab:supp-order} gives the overall accuracies behind \cref{fig:order}a,b. Our drop under shuffling or reversal does not differ significantly from that of the full model on either benchmark (paired bootstrap, all 95\% intervals include zero). HoliTom, already close to chance on TVBench at this budget, changes by only 1.2 points when the frames are reversed.

\begin{table}[t]
\centering
\caption{\textbf{Frame-order test.} The 32 sampled frames are shuffled (one fixed permutation per video) or reversed before the vision encoder; $\Delta$ is the change from the original order, computed before rounding. Ours and HoliTom use 96 tokens. \na: not run.}
\label{tab:supp-order}
\setlength{\tabcolsep}{3pt}
\resizebox{\linewidth}{!}{%
\begin{tabular}{llccccc}
\toprule
\textbf{Benchmark} & \textbf{Model} & \textbf{Orig.} & \textbf{Shuf.} & $\Delta$ & \textbf{Rev.} & $\Delta$ \\
\midrule
\multirow{3}{*}{TVBench} & Full    & 47.2 & 37.8 & $-9.4$ & 31.9 & $-15.4$ \\
                         & Ours    & 46.0 & 38.6 & $-7.5$ & 32.9 & $-13.1$ \\
                         & HoliTom & 34.5 & \na  & \na    & 33.2 & $-1.2$ \\
\midrule
\multirow{2}{*}{TempCompass} & Full & 69.5 & 61.9 & $-7.6$ & 53.5 & $-16.0$ \\
                             & Ours & 67.9 & 60.3 & $-7.6$ & 52.4 & $-15.6$ \\
\bottomrule
\end{tabular}}
\end{table}

\section{Time-to-First-Token at Other Budgets}
\label{sec:supp-ttft}

\Cref{fig:supp-ttft} repeats the breakdown of \cref{fig:ttft} at 1.5\% and 5\% retention, measured in the same way. The ordering matches that at 3\% retention. Our method is the fastest at both budgets, on par with EarlyTom at 1.5\% (400 vs.\ 401~ms) and 11~ms faster at 5\% (411 vs.\ 422~ms), and it is 43--188~ms and 40--192~ms faster than the other methods, respectively.

\section{Qualitative Results}
\label{sec:supp-qual}

\noindent\textbf{Reconstruction.} \Cref{fig:supp-recon} shows the learned factorization on two further clips, in the layout of \cref{fig:recon}. The pattern is the same: the \TIV-only reconstruction already matches the static background, and adding each frame's \TV{} tokens mainly improves the regions that move, the player's arms, the ball and his body as he shoots and walks out of view (a), and the dog as it jumps toward the raised hand (b).

\begin{figure}[!htb]
\centering
\includegraphics[width=\linewidth]{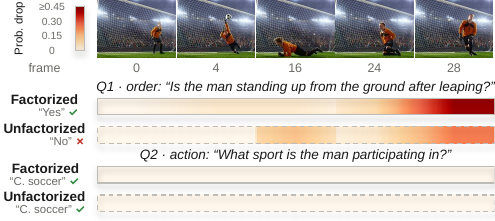}
\caption{\textbf{Per-window \TV{} knockout} at 96 tokens, for a temporal (order) and a general (action) question. Each strip shows $1-p(\text{hidden})/p(\text{full})$, the relative drop in the probability of the model's answer when a window's \TV{} tokens are hidden (darker = larger), for the factorized and unfactorized models.}
\label{fig:supp-knockout}
\end{figure}

\noindent\textbf{\TV{} knockout.} \Cref{fig:supp-knockout} hides the \TV{} tokens of one window of frames at a time and measures how much the probability of the model's answer drops. Hiding the \TV{} tokens of the final frames, where the man stands up, sharply lowers the probability of the correct answer to the order question, while other windows barely matter; the action question relies on \TIV{} and barely changes when any \TV{} window is hidden.

\begin{figure*}[tp]
  \centering
  \includegraphics[width=\textwidth]{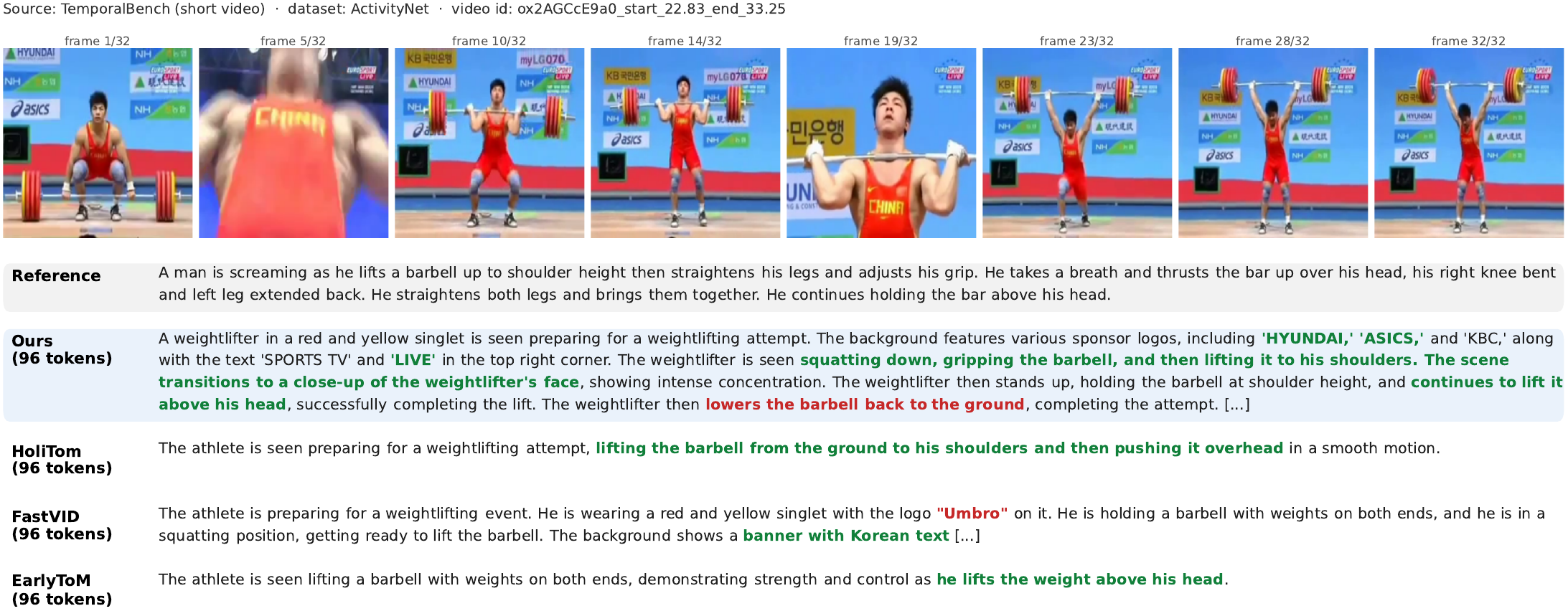}\par\vspace{14pt}
  \includegraphics[width=\textwidth]{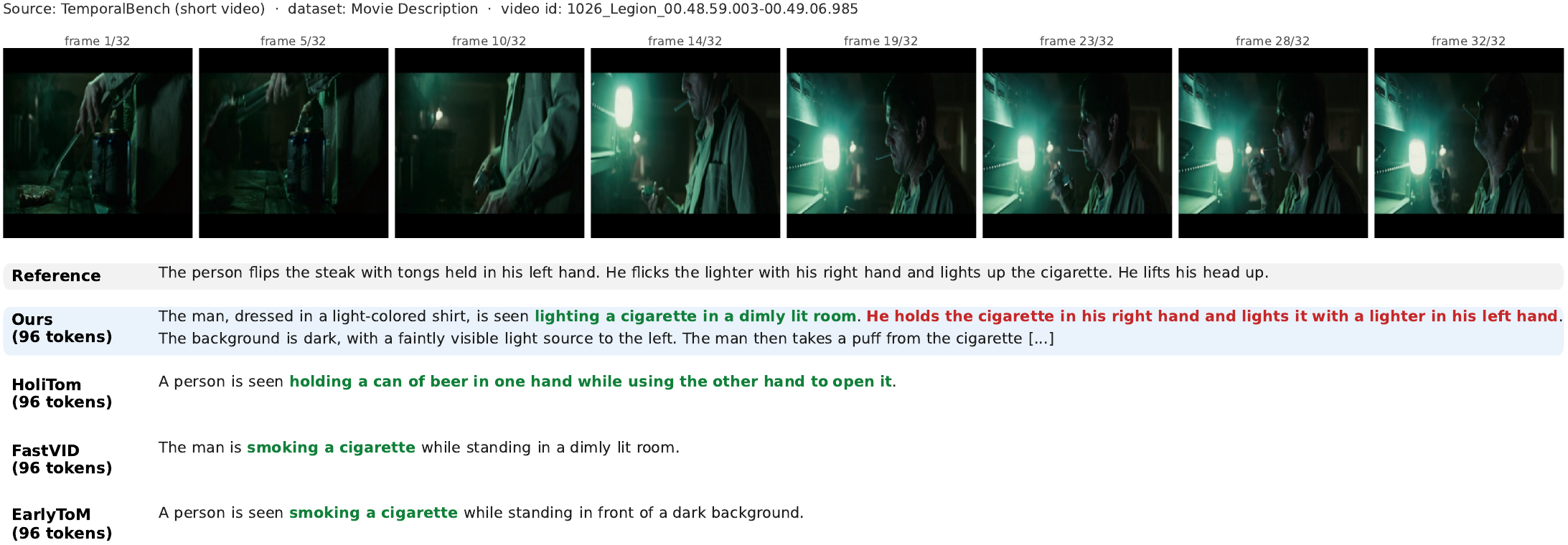}
  \caption{\textbf{Video descriptions at 96 tokens} (1.5\% retention, LLaVA-OV-7B). Green: correct detail; red: wrong detail, verified manually against the video; [\dots]: omitted text. The reference is the TemporalBench caption.}
  \label{fig:supp-desc-1}
\end{figure*}

\begin{figure*}[tp]
  \centering
  \includegraphics[width=\textwidth]{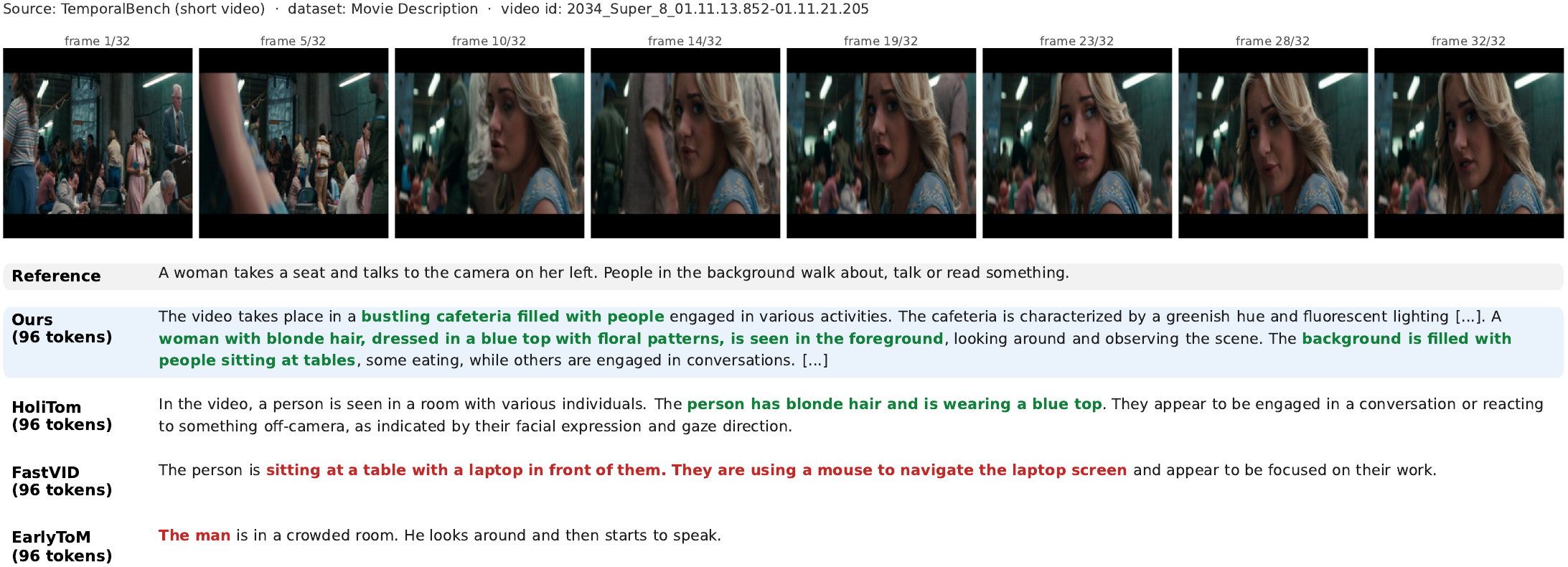}\par\vspace{14pt}
  \includegraphics[width=\textwidth]{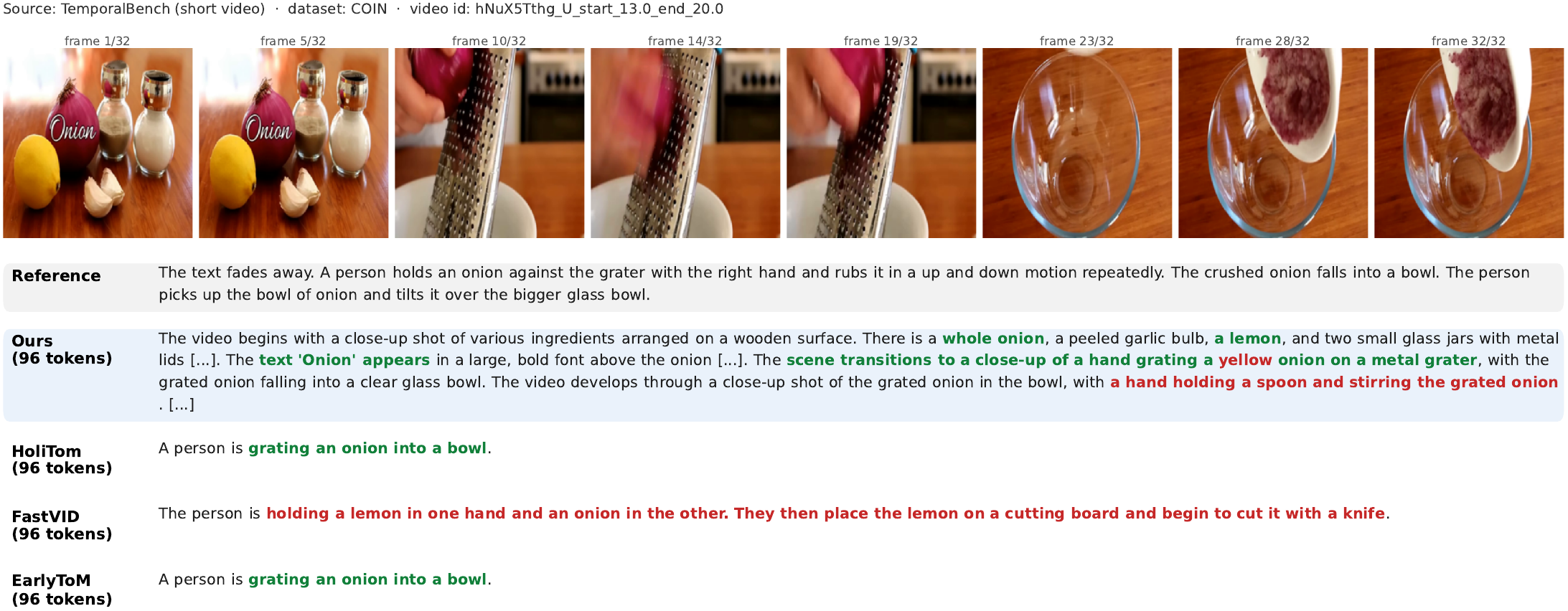}
  \caption{\textbf{Video descriptions at 96 tokens}, continued. Notation as in \cref{fig:supp-desc-1}.}
  \label{fig:supp-desc-2}
\end{figure*}

\noindent\textbf{Video descriptions.} \Cref{fig:supp-desc-1,fig:supp-desc-2} show how much detail 96 tokens (1.5\% retention) keep. We ask each method to describe four short videos from TemporalBench~\cite{temporalbench}, whose human-written captions serve as references; each panel gives the source dataset, the video ID and the indices of the frames shown. All methods use LLaVA-OV-7B with 96 visual tokens, the same prompt and greedy decoding with at most 256 generated tokens. We checked every description against the video manually and mark correct details in green and wrong ones in red; [\dots] marks omitted text.
Our descriptions are the most detailed: they name objects, clothing and on-screen text (\eg the sponsor logos in \cref{fig:supp-desc-1}) and follow changes over time, such as the transition to a close-up of the lifter's face and the lift above his head. The baselines give shorter descriptions that are often correct but generic, and FastVID and EarlyTom occasionally hallucinate. 

\section{Limitations and Future Work}
\label{sec:supp-limitations}

\noindent\textbf{Limitations.} Our compressor preserves fine-grained temporal information at 1.5--5\% retention and shows that keeping per-frame change, not only shared content, matters for temporal understanding. However, it does not generalize at inference time beyond the frame rates it was trained on. When the frame rate differs, accuracy saturates, both when the model is applied zero-shot and when the projector is adapted to the new frame rate.

\noindent\textbf{Future work.} The factorization fits streaming video naturally. A stream can be split into chunks, each compressed into \TIV{} tokens for its shared content and per-frame \TV{} tokens for change, so that both the content of each chunk and the change within it stay available. This requires two extensions of the current framework: a policy for chunking live video, and a memory module that keeps and updates the tokens of past chunks under a fixed budget, for instance by keeping clip-level \TIV{} tokens of older chunks and \TV{} tokens only where change occurs. Since streaming video understanding also depends on relating events over time, we see it as a natural next application of temporally factorized compression.

\end{document}